\documentclass{article}

\usepackage[utf8]{inputenc}
\usepackage[T1]{fontenc}

\PassOptionsToPackage{table, dvipsnames}{xcolor}
\usepackage{xcolor}

\PassOptionsToPackage{colorlinks=true, citecolor=blue, linkcolor=blue, urlcolor=black}{hyperref}

\usepackage{arxiv}
\usepackage[utf8]{inputenc}
\usepackage[T1]{fontenc}
\usepackage{url}
\usepackage{booktabs}
\usepackage{nicefrac}
\usepackage{microtype}
\usepackage{lipsum}
\usepackage{graphicx}
\usepackage{natbib}
\usepackage{doi}
\usepackage{algorithm}
\usepackage{algpseudocode}%
\usepackage{listings}%
\usepackage{multirow}
\usepackage{multicol}
\usepackage{amsmath,amssymb,amsfonts}
\usepackage{amsthm}
\usepackage{mathrsfs}
\usepackage{float}
\usepackage{bm}
\usepackage{caption}
\usepackage{hyperref}

\usepackage{tabularx}
\usepackage{array}
\usepackage{pdflscape}

\title{Mean-teacher-guided iterative data refinement for self-supervised distributed acoustic sensing data denoising}

\author{
	\href{https://orcid.org/0009-0005-6211-6468}{\includegraphics[scale=0.06]{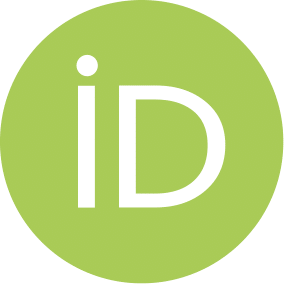}\hspace{1mm}Huanhuan~Tang}, {Shijun Cheng},  {Xiangfang Zeng}, and {Weijian Mao}\\
	Research Center for Computational and Exploration Geophysics, State Key Laboratory of Precision Geodesy\\
	Innovation Academy for Precision Measurement Science and Technology, Chinese Academy of Sciences\\
	Wuhan 430077, China \\
    [3ex]
  $^{*}$Corresponding author: \textbf{Shijun Cheng}~(\texttt{sjcheng.academic@gmail.com})
}

\renewcommand{\shorttitle}{MTIDR for DAS denoising}

\hypersetup{
pdftitle={A template for the arxiv style},
pdfsubject={q-bio.NC, q-bio.QM},
pdfauthor={David S.~Hippocampus, Elias D.~Striatum},
pdfkeywords={First keyword, Second keyword, More},
}

\begin{document}
\maketitle

\begin{abstract}

Distributed acoustic sensing (DAS) records are often contaminated by strong random and coupling noise, and clean labels for supervised denoising are rarely available. Self-supervised methods based on Noisier2Noise and iterative data refinement (IDR) avoid this requirement by progressively refining pseudo-labels produced by the network itself. In IDR, however, the teacher network that generates the pseudo-labels is a hard copy of the student from the previous epoch. The training target therefore changes abruptly between epochs, and errors in the copied weights can accumulate during refinement. To address this, a Mean Teacher-based IDR (MTIDR) method was proposed for robust self-supervised denoising of DAS data. MTIDR inherits the two-stage warm-up and refinement structure of IDR but replaces the hard copy with a teacher whose weights are an exponential moving average (EMA) of the student weights and are updated at every iteration. An adaptive decay schedule lets the teacher follow the student closely during warm-up and become more stable during refinement, and a consistency loss between the student and teacher outputs provides additional supervision. The method requires no clean labels and adds no trainable parameters. Synthetic experiments demonstrated that MTIDR suppresses coupling noise more completely than IDR, causes less damage to the effective signal, and remains stable throughout training, whereas the performance of IDR fluctuates and degrades in the late stage. Applications to a DAS vertical seismic profile record and two Utah FORGE records with strong and weak signals showed that MTIDR reduces signal leakage and removes strong coherent noise more completely than IDR.
\end{abstract}


\section{Introduction}

Distributed acoustic sensing (DAS), with its high spatial resolution, long-distance monitoring capability, and low-cost deployment, has become a key observational tool in seismic exploration, seafloor monitoring, and hydraulic fracturing monitoring \citep{parker2014distributed, kavousi2017correlating, xie2025using}. It turns a standard optical fiber into a dense array of strain-rate sensors with meter-scale channel spacing. This acquisition mode, however, comes at a cost in data quality. During acquisition, multiple noise sources are coupled into the records, including system noise, coupling noise, and environmental interference. These noises often obscure the effective signal and exhibit nonstationary and non-Gaussian characteristics. Their properties also depend on the interrogator, the fiber deployment, and the site conditions, and therefore vary from one survey to another. Such noise poses serious challenges to subsequent processing steps such as phase picking and imaging \citep{chen2023denoising, lapins2024n2n}. Effective noise suppression is thus a key step in DAS data processing.

Conventional methods suppress DAS noise by exploiting the differences between signal and noise in a transform domain or in the data structure. Frequency--wavenumber (FK) filtering is a common choice, since the dense spatial sampling of DAS gives a well-resolved FK spectrum. \cite{isken2022denoising} adapt the Goldstein filter to the FK domain, which suppresses incoherent noise while enhancing the coherent wavefield. Sparse transforms are another option. \cite{atterholt2022unified} use the curvelet frame to separate earthquake signals from both coherent and stochastic noise. For the coupling noise in DAS vertical seismic profile (VSP) data, morphological component analysis (MCA) has been widely adopted. \cite{chen2018das} use continuous wavelet and discrete cosine transform dictionaries to sparsely represent the signal and the coupling noise. \cite{hou2021adaptive} extend this idea to a local MCA that accounts for time-varying noise, and \cite{wu2023distributed} suppress coupling noise through local sparse optimization. Methods based on empirical mode decomposition (EMD) and rank reduction have also been applied to DAS VSP data \citep{tang2023simultaneous, tang2025edcc}. A single filter, however, rarely handles all types of DAS noise. \cite{chen2023denoising} therefore combine band-pass, structure-oriented median, and dip filters into an integrated denoising framework. Such filtering inevitably removes part of the signal as well. To reduce this leakage, \cite{chen2024sigrecover} proposes SigRecover, which recovers the useful signal from the removed noise. These methods are physically interpretable and do not need training data. However, they rely on prior assumptions, such as linear events, sparsity in a fixed dictionary, or spectral separation between signal and noise. Such assumptions often fail when the noise overlaps the signal in frequency and wavenumber. Their parameters must also be tuned for each dataset, which makes consistent processing of large DAS volumes difficult.

Deep learning offers a data-driven alternative. Instead of relying on hand-crafted assumptions, it learns the separation of signal and noise from the data. Early work mainly followed the supervised paradigm. Networks such as convolutional neural networks (CNNs) and U-Net offer strong feature extraction and nonlinear mapping capabilities, and they have achieved better denoising results than conventional methods \citep{sun2025research}. \cite{zhao2020distributed} propose a CNN-based supervised denoiser that suppresses several common types of noise simultaneously. They build the training set from field and synthetic data, because no public DAS VSP training set was available. \cite{feng2021denoising} develop a multichannel singular value decomposition denoising CNN that extracts features from the singular spectrum rather than the time domain. This network effectively suppresses multiple noise types in DAS VSP data. \cite{dong2020denoising} propose a convolutional adversarial network for DAS data, in which a generator and a discriminator are trained against each other with a loss-balance strategy. \cite{dong2022multiscale} combine multiscale features with a spatial attention mechanism to separate weak reflections from strong background noise. \cite{yang2023supervised} generate training labels from field DAS data with the integrated framework of \cite{chen2023denoising} and train a network to attenuate strong and complex noise. \cite{yang2023slknet} further introduce an attention-based network, SLKNet, for denoising downhole DAS data. \cite{sun2020attenuation} propose a customized U-Net that uses element-wise summation in the skip connections. This design fuses high- and low-level features and mitigates vanishing gradients, which improves the suppression of marine seismic interference noise. \cite{fu2026deep} incorporate the Zoeppritz equations into the construction of synthetic training data and use a generative adversarial network to denoise PP-wave angle gathers. These studies address the low signal-to-noise ratio (SNR) of seismic data acquired under different configurations by designing different network models and training sets. However, they all depend strongly on clean--noisy data pairs. Clean labels are extremely difficult to obtain in practice, and the distribution gap between synthetic and field data limits generalization to field data \citep{zhang2019seismic, saad2022unsupervised}. This gap is especially severe for DAS, because its noise is difficult to simulate numerically. Labels produced by conventional filters avoid the synthetic-to-field gap, but the network then inherits the residual noise and signal leakage of those filters.

Unsupervised and self-supervised learning remove the need for clean labels. Unsupervised methods usually fit a network directly to the noisy data and rely on the network structure or an external guide to separate signal from noise. \cite{yang2023unsupervised} design an encoder--decoder network built from dense, fully connected blocks that attenuates DAS noise without labels. \cite{saad2024noise} use band-pass filtered data as the training target and the continuous wavelet transform (CWT) of the data as a guide, so that the network recovers signals that the band-pass filter alone cannot separate. \cite{cui2025unsupervised} combine the deep image prior with an attention mechanism to suppress strong background noise in DAS VSP data. These methods work on the target data itself, but their results depend on the guide or on when the fitting is stopped.

Self-supervised learning (SSL) methods instead construct supervision signals directly from the noisy data. Representative work follows two main routes. The first is the blind-spot network, which masks the central pixel so that the network learns to restore it from neighboring samples \citep{birnie2021self}. Based on its variant Noise2Void, \cite{liu2021unsupervised} construct training pairs using the spatial correlation of effective signals in adjacent traces, and \cite{liu2022similarity} construct training pairs using the self-similarity of seismic images. In addition, \cite{xu2023s2s} use Self2Self, another variant, with a trace-by-trace masking strategy to denoise seismic data using only the observed noisy data. These methods, however, assume that the noise is independent between neighboring samples. This assumption breaks down for the spatially coherent noise common in DAS records, such as coupling noise. The second route is the Noise2Noise (N2N) framework \citep{lehtinen2018noise2noise, zhao2023sample2sample}, which trains the network on multiple independent noisy observations of the same signal. In DAS applications, it is particularly suitable for multichannel or multifiber data \citep{lapins2024n2n}. Such repeated observations, however, are rarely available in practice.  \cite{cheng2024effective} relaxed this requirement with a Noisier2Noise-based framework. It adds extra noise to the observed data and uses the noisier data to predict the original noisy data. A warm-up stage followed by iterative data refinement (IDR) then progressively improves the pseudo-labels. \cite{tang2026attenuating} extended this framework to DAS VSP data by extracting pure noise from field records with an improved EMD method.

The Noisier2Noise-based IDR framework is well suited to DAS, because it learns directly from the target data and has proven effective against coupling noise \citep{tang2026attenuating}. Its weak point lies in how the pseudo-labels are updated. At each epoch, the pseudo-labels are produced by a hard copy of the network from the previous epoch. The training target therefore changes abruptly between epochs. It also inherits the random errors of a single snapshot of the network weights. Since IDR is a bootstrapping process, these errors are fed back into the next round of pseudo-labels and may accumulate as signal leakage or residual noise. Field data provide no ground truth to detect such drift, nor to select the best checkpoint. A stable pseudo-label update is thus essential for robust DAS denoising.

A similar problem arises in semi-supervised learning, where a model is partly trained on targets generated by itself. The Mean Teacher framework addresses it \citep{tarvainen2017mean}. In this framework, the teacher weights are an exponential moving average (EMA) of the student weights over training iterations. The teacher is thus a temporal ensemble of the student, and its outputs are smoother and less noisy than those of any single snapshot. These outputs serve as stable targets for consistency regularization. The extra cost is small: one additional forward pass per iteration and no extra trainable parameters. In geophysics, the framework has been successfully applied to seismic event detection \citep{hasabnis2025introducing}, low-frequency extension of seismic data \citep{hu2025self}, seismic resolution enhancement \citep{cai2026seismic, shi2026ckdsr}, seismic data interpolation \citep{wang2025self}, and fault detection \citep{zhou2025fault}. Its use in SSL seismic denoising, however, has received little attention \citep{lin2026dynamic}.

Motivated by this, we integrate the Mean Teacher framework into the Noisier2Noise-based IDR framework and propose a self-supervised denoising method for DAS data, termed MTIDR. MTIDR inherits the two-stage structure of the self-supervised denoising method of \cite{cheng2024effective}, hereafter referred to as IDR. In the warm-up stage, the network learns to map noisier data, generated by adding noise to the observed data, back to the observed data. In the IDR stage, the pseudo-labels come from a teacher network. Unlike IDR, this teacher is not copied from the student at each epoch. Its weights are an EMA of the student weights and are updated after every optimization step, so the pseudo-labels change gradually rather than abruptly. The EMA decay increases during warm-up, which lets the teacher follow the student closely at first and become more stable later. During IDR, a consistency loss further encourages the student and teacher to give the same output for two independent noise realizations of the same pseudo-label. After training, the teacher network is used for inference. The main contributions of this work are as follows:
\begin{itemize}
    \item We replace the hard-copy teacher in IDR with an EMA teacher, which provides smoothly evolving pseudo-labels and limits the accumulation of errors during iterative refinement.
    \item We design an adaptive EMA decay schedule for the warm-up and IDR stages, together with a student--teacher consistency loss whose weight is gradually increased during IDR.
    \item We validate MTIDR on synthetic data and several field DAS datasets contaminated by random noise, coupling noise, and complex horizontally and vertically interleaved noise. Compared with IDR method, MTIDR suppresses multiple types of DAS noise without clean labels, and its performance remains stable across training epochs.
\end{itemize}

The remainder of this paper is organized as follows. We first review the Noisier2Noise-based IDR framework and then describe the proposed Mean Teacher strategy in detail. Next, we present the numerical experiments on synthetic and field data. Finally, we discuss the results and limitations of the method and draw our conclusions.

\section{METHOD}

We first review the Noisier2Noise-based IDR framework on which MTIDR is built, with emphasis on how its pseudo-labels are updated. We then show how MTIDR replaces this update with a Mean Teacher scheme. The network shared by both methods is described at the end.

\begin{figure}[!htb]
\centering
\includegraphics[width=0.9\textwidth]{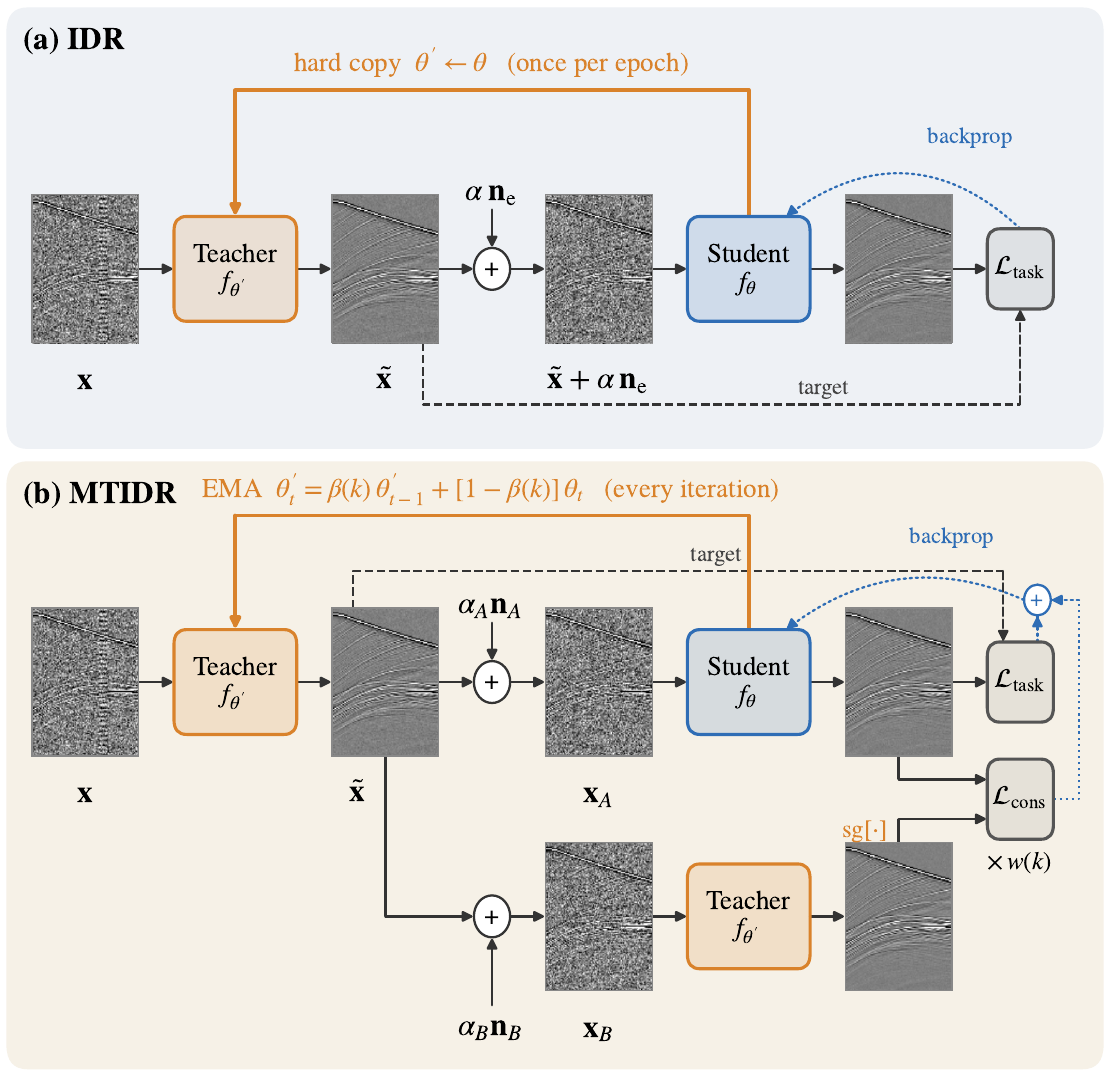}
\caption{Training frameworks of (a) IDR and (b) MTIDR. In both frameworks, the teacher $f_{\theta^{\prime}}$ denoises the observed data $\mathbf{x}$ to produce the pseudo-label $\tilde{\mathbf{x}}$, which is corrupted with additional noise and fed to the student $f_{\theta}$; the pseudo-label also serves as the target of the task loss $\mathcal{L}_{\mathrm{task}}$ (dashed line). In IDR, the student is updated by back-propagating $\mathcal{L}_{\mathrm{task}}$ (dotted line), and the teacher is overwritten by the student once per epoch. In MTIDR, the teacher additionally processes an independently corrupted copy of the pseudo-label, $\mathbf{x}_{B}$, and its output provides the target of the consistency loss $\mathcal{L}_{\mathrm{cons}}$, where $\mathrm{sg}[\cdot]$ denotes the stop-gradient operation. The student is updated by back-propagating $\mathcal{L}_{\mathrm{task}} + w(k)\,\mathcal{L}_{\mathrm{cons}}$, and the teacher is updated by an EMA of the student weights after every iteration.}
\label{fig_compare_method}
\end{figure}

\subsection{Review of the Noisier2Noise-based IDR framework}

We consider the observed DAS record as
\begin{equation}
\mathbf{x} = \mathbf{s} + \mathbf{n},
\label{eq1}
\end{equation}
where $\mathbf{s}$ is the effective signal and $\mathbf{n}$ is the noise. Since $\mathbf{s}$ is unknown, the Noisier2Noise strategy builds training pairs from $\mathbf{x}$ itself \citep{cheng2024effective}. A noise sample $\mathbf{n}_{\mathrm{e}}$ is first extracted from the data, for example by low-pass or high-pass filtering, by FK filtering, or by taking the recording before the first arrivals. For DAS data with strong coupling noise, the EMD-based extraction of \cite{tang2026attenuating} can also be used. A noisier version of the data is then generated as
\begin{equation}
\mathbf{x}' = \mathbf{x} + \alpha\, \mathbf{n}_{\mathrm{e}},
\label{eq2}
\end{equation}
where $\alpha$ is a noise-level parameter. In each training batch, $\alpha$ is drawn at random from $[\alpha_{\min}, \alpha_{\max}]$, which exposes the network to a range of noise levels and compensates for the amplitude mismatch between the extracted and the actual noise. A denoising network $f_{\theta}$ with parameters $\theta$ is trained to map $\mathbf{x}'$ back to $\mathbf{x}$ by minimizing
\begin{equation}
\mathcal{L}_{\mathrm{task}}(\mathbf{u}, \mathbf{v}) = \left\| \mathbf{u} - \mathbf{v} \right\|_{1} + \lambda \left[ 1 - \mathrm{MS\text{-}SSIM}(\mathbf{u}, \mathbf{v}) \right],
\label{eq3}
\end{equation}
with $\mathbf{u} = f_{\theta}(\mathbf{x}')$ and $\mathbf{v} = \mathbf{x}$. The first term measures the pixel-wise misfit, and the second term, based on the multiscale structural similarity (MS-SSIM), preserves the structure of the seismic events. The weight $\lambda$ balances the two terms. Its appropriate value depends on the signal characteristics and noise level of the data, so we select it empirically for each dataset and report the values in the numerical examples. We call this stage warm-up, because it gives the network a basic denoising capability on which the later refinement builds.

Warm-up alone, however, learns a noisier-to-noisy mapping rather than the desired noisy-to-clean mapping, because its target $\mathbf{x}$ still contains noise. IDR reduces this bias by progressively replacing the target with a denoised estimate \citep{cheng2024effective}. At epoch $k$ of the refinement stage, the network from the previous epoch denoises the observed data to give the pseudo-label
\begin{equation}
\tilde{\mathbf{x}}^{(k)} = f_{\theta^{(k-1)}}(\mathbf{x}),
\label{eq4}
\end{equation}
and the network is trained on the new pair $(\tilde{\mathbf{x}}^{(k)} + \alpha\, \mathbf{n}_{\mathrm{e}},\, \tilde{\mathbf{x}}^{(k)})$ with the loss in equation~\ref{eq3}. As the pseudo-labels become cleaner, the training pairs move closer to the noisy--clean distribution. In practice, equation~\ref{eq4} is implemented with a second network, which we call the teacher, whose parameters $\theta'$ are overwritten at the start of each epoch:
\begin{equation}
\theta' \leftarrow \theta.
\label{eq5}
\end{equation}

This hard-copy update makes the refinement unstable in two ways. First, the teacher stays fixed within an epoch and then jumps to the current student, so the training target changes abruptly between epochs. Second, the copied weights are a single snapshot of a stochastic optimization. Their errors pass directly into the pseudo-labels of the next epoch, and because the student is trained to reproduce these pseudo-labels, the errors can accumulate over the refinement process. Both problems stem from how the teacher is updated rather than from the two-stage structure itself. In the next subsection, we therefore keep the two stages of IDR and redesign only the teacher.

\subsection{Mean Teacher IDR}

MTIDR keeps the warm-up and refinement stages of IDR and changes only the teacher, namely how it is updated and how it supervises the student. Figure~\ref{fig_compare_method} compares the two frameworks. We describe the changes in turn, starting with the teacher update, which addresses the abrupt change of the training target.

\subsubsection{EMA teacher}

The student and the teacher share the same network architecture. The teacher is initialized with the student weights and receives no gradient. Instead, after every optimization step $t$ of the student, its parameters are updated as
\begin{equation}
\theta'_{t} = \beta_{t}\, \theta'_{t-1} + (1 - \beta_{t})\, \theta_{t},
\label{eq6}
\end{equation}
where $\beta_{t} \in [0, 1)$ is the decay coefficient. Unrolling equation~\ref{eq6} shows that $\theta'_{t}$ is a weighted average of all past student weights, with weights that decay exponentially into the past. The effective averaging window is about $1/(1-\beta_{t})$ iterations, that is, about 1000 iterations for $\beta_{t} = 0.999$. The teacher is therefore a temporal ensemble of the student, and it is less sensitive to the random fluctuations of any single update.

Equation~\ref{eq6} also includes IDR as a special case. Setting $\beta_{t} = 1$ within an epoch and $\beta_{t} = 0$ at the first iteration of each epoch recovers the hard copy in equation~\ref{eq5}. MTIDR replaces this on-off update with a continuous one, so the teacher, and hence the pseudo-labels, change gradually during training.

\subsubsection{Adaptive decay schedule}

How closely the teacher follows the student is controlled by the decay coefficient, and a fixed value forces a trade-off. A small $\beta$ lets the teacher follow the student quickly but provides little averaging, whereas a large $\beta$ gives stable targets but makes the teacher lag behind a student that is still changing rapidly. Since the student changes fastest early in training, we let the decay coefficient grow during warm-up and keep it fixed during refinement:
\begin{equation}
\beta(k) =
\begin{cases}
\beta_{0} + \left( \beta_{\max} - \beta_{0} \right) \dfrac{k}{K_{\mathrm{w}}}, & k < K_{\mathrm{w}}, \\[8pt]
\beta_{\max}, & k \ge K_{\mathrm{w}},
\end{cases}
\label{eq7}
\end{equation}
where $k$ is the current epoch and $K_{\mathrm{w}}$ is the number of warm-up epochs. The coefficient $\beta_{0}$ is the initial decay value at the start of training, and $\beta_{\max}$ is the final value reached at the end of warm-up and kept throughout refinement, with $\beta_{0} < \beta_{\max} < 1$. Their values are given in the numerical examples. The decay coefficient is held constant within an epoch, so every iteration $t$ of epoch $k$ uses $\beta_{t} = \beta(k)$ in equation~\ref{eq6}. Although the teacher does not generate pseudo-labels during warm-up, it is updated throughout this stage. When refinement starts, the teacher has thus accumulated a history of student weights and already provides a stable initial target.

\subsubsection{Training objective}

With the teacher defined, we now turn to how it supervises the student during refinement. It does so in two ways: it generates the pseudo-label, and it provides a second target through a consistency loss. The pseudo-label is obtained from the observed data:
\begin{equation}
\tilde{\mathbf{x}} = f_{\theta'}(\mathbf{x}).
\label{eq8}
\end{equation}
Two noisier versions of the same pseudo-label are then built with independent noise realizations and independently drawn noise levels:
\begin{equation}
\mathbf{x}_{A} = \tilde{\mathbf{x}} + \alpha_{A}\, \mathbf{n}_{A}, \qquad
\mathbf{x}_{B} = \tilde{\mathbf{x}} + \alpha_{B}\, \mathbf{n}_{B}.
\label{eq9}
\end{equation}
The student takes $\mathbf{x}_{A}$ as input, and the teacher takes $\mathbf{x}_{B}$. The student is trained by minimizing
\begin{equation}
\mathcal{L} = \mathcal{L}_{\mathrm{task}}\big( f_{\theta}(\mathbf{x}_{A}), \tilde{\mathbf{x}} \big) + w(k)\, \mathcal{L}_{\mathrm{cons}},
\label{eq10}
\end{equation}
where the consistency loss
\begin{equation}
\mathcal{L}_{\mathrm{cons}} = \left\| f_{\theta}(\mathbf{x}_{A}) - \mathrm{sg}\big[ f_{\theta'}(\mathbf{x}_{B}) \big] \right\|_{2}^{2}
\label{eq11}
\end{equation}
asks the student to agree with the teacher on the same pseudo-label under a different noise realization. The operator $\mathrm{sg}[\cdot]$ stops the gradient, so the teacher is updated only through equation~\ref{eq6}. The first term of equation~\ref{eq10} drives the student toward the pseudo-label, and the second term encourages predictions that do not depend on the particular noise realization.

The consistency term is only useful if the teacher is reliable, which is not yet the case when refinement begins. Enforcing it at full strength at that point would inject unreliable gradients. We therefore increase the consistency weight quadratically over the refinement stage:
\begin{equation}
w(k) = w_{\max} \left( \frac{k - K_{\mathrm{w}}}{K - K_{\mathrm{w}}} \right)^{2}, \qquad k \ge K_{\mathrm{w}},
\label{eq12}
\end{equation}
where $K$ is the total number of epochs and $w_{\max}$ is the maximum consistency weight. During warm-up, $w(k) = 0$ and the pseudo-label $\tilde{\mathbf{x}}$ in equations~\ref{eq9} and \ref{eq10} is replaced by the observed data $\mathbf{x}$, so that equation~\ref{eq10} reduces to the warm-up objective in equation~\ref{eq3}.

\subsubsection{Training and inference}

Algorithm~\ref{alg1} combines the components above into a single training loop. Compared with IDR, MTIDR requires one extra teacher forward pass for the consistency term and one EMA update per iteration, and it adds no trainable parameters. After training, the teacher is applied to the observed data to obtain the denoised result, $\hat{\mathbf{s}} = f_{\theta'}(\mathbf{x})$. We use the teacher rather than the student because its weights average the training history and are therefore more stable than the student weights at any single iteration.

\begin{algorithm}[!htb]
\caption{Training procedure of MTIDR.}
\label{alg1}
\begin{algorithmic}[1]
\Require Observed DAS data $\{\mathbf{x}\}$, noise samples $\{\mathbf{n}_{\mathrm{e}}\}$, total epochs $K$, warm-up epochs $K_{\mathrm{w}}$
\State Initialize student $\theta$; set teacher $\theta' \gets \theta$
\For{$k = 0$ to $K-1$}
    \State Compute $\beta(k)$ with equation~\ref{eq7} and $w(k)$ with equation~\ref{eq12}
    \For{each mini-batch $\mathbf{x}$}
        \If{$k < K_{\mathrm{w}}$}
            \State $\tilde{\mathbf{x}} \gets \mathbf{x}$ \Comment{warm-up: observed data as target}
        \Else
            \State $\tilde{\mathbf{x}} \gets f_{\theta'}(\mathbf{x})$ \Comment{refinement: teacher pseudo-label}
        \EndIf
        \State Draw $\alpha_{A}, \alpha_{B} \sim \mathcal{U}[\alpha_{\min}, \alpha_{\max}]$ and noise samples $\mathbf{n}_{A}, \mathbf{n}_{B}$
        \State Build $\mathbf{x}_{A}$ and $\mathbf{x}_{B}$ with equation~\ref{eq9}
        \State Compute $\mathcal{L}$ with equation~\ref{eq10} \Comment{$\mathcal{L}_{\mathrm{cons}}$ only if $k \ge K_{\mathrm{w}}$}
        \State Update $\theta$ by one optimizer step on $\mathcal{L}$
        \State Update $\theta'$ with equation~\ref{eq6} using $\beta(k)$
    \EndFor
\EndFor
\State \Return teacher $\theta'$; denoised data $\hat{\mathbf{s}} = f_{\theta'}(\mathbf{x})$
\end{algorithmic}
\end{algorithm}

\subsection{Network architecture}

MTIDR does not depend on a particular network, because the EMA update and the loss act only on the network parameters and outputs. In this study, both the student and the teacher use the lightweight U-Net of \cite{cheng2024effective}. The encoder has five downsampling blocks with a fixed width of 48 channels. The first block contains two $3\times3$ convolutions and each of the other blocks contains one; every convolution is followed by a leaky rectified linear unit (LeakyReLU) with a negative slope of 0.1, and each block ends with $2\times2$ max pooling. At the bottleneck, one more convolution is applied before the features are upsampled by a factor of two. The decoder has four blocks. Each block concatenates the upsampled features with the skip features from the encoder at the same resolution, applies two $3\times3$ convolutions with 96 output channels, and upsamples by a factor of two. The final block concatenates the decoder features with the network input and applies three convolutions with 64, 32, and 1 output channels. This direct use of the input helps preserve weak, high-frequency events. All upsampling uses nearest-neighbor interpolation instead of transposed convolution, which avoids checkerboard artifacts. The input is padded to a multiple of 32 by edge replication and cropped back to its original size at the output.

\section{SYNTHETIC DATA EXAMPLE}

We test MTIDR on one synthetic dataset and three field DAS datasets. We begin with the synthetic data, which allow a quantitative comparison against the clean reference and let us track how the denoising quality evolves during training. The field examples follow in the next section.

We compare MTIDR with IDR \citep{cheng2024effective}. For each dataset, the two methods share the same network, training data, noise samples, and training schedule, and they differ only in how the teacher is updated and in the consistency term. Any difference in the results can therefore be attributed to the proposed teacher update. Both methods are trained with the AdamW optimizer \citep{loshchilov2019decoupled}, and all experiments are run on a single NVIDIA RTX 2080 Ti GPU with 11 GB of memory. For MTIDR, we use $\beta_{0} = 0.99$, $\beta_{\max} = 0.999$, and $w_{\max} = 0.1$ in synthetic examples, and $\beta_{0} = 0.90$, $\beta_{\max} = 0.99$, and $w_{\max} = 0.1$ for field examples. The learning rate, the number of epochs, and the length of the warm-up stage depend on the dataset and are given in each example.

Because the clean data are known, we measure the denoising quality with the SNR and the mean absolute error (MAE):
\begin{equation}
\mathrm{SNR} = 10 \log_{10} \frac{\left\| \mathbf{s} \right\|_{2}^{2}}{\left\| \hat{\mathbf{s}} - \mathbf{s} \right\|_{2}^{2}},
\label{eq13}
\end{equation}
\begin{equation}
\mathrm{MAE} = \frac{1}{MN} \left\| \hat{\mathbf{s}} - \mathbf{s} \right\|_{1},
\label{eq14}
\end{equation}
where $\mathbf{s}$ is the clean data, $\hat{\mathbf{s}}$ is the denoised data, and $M$ and $N$ are the numbers of traces and time samples.

The synthetic data are generated from the SEAM Phase I model \citep{fehler2011seam} by acoustic finite-difference modeling with a 20 Hz Ricker wavelet. The dataset contains 80 shots. Each shot has 384 traces with a spacing of 10 m and 1024 time samples with a sampling interval of 4 ms. Each shot is denoised independently, and the data are divided into $128 \times 128$ patches for training. To make the noise realistic, we do not use pure Gaussian noise. Instead, the noise samples $\mathbf{n}_{\mathrm{e}}$ in equation~\ref{eq2} are patches cropped from the region before the first arrivals of the field DAS VSP record (Figure~\ref{fig7}a), and the noise level $\alpha$ is drawn from $[1, 2]$. Both methods are trained for 500 epochs, of which the first 100 epochs form the warm-up stage. A total of 1575 samples are used for training. The batch size is 24. The initial learning rate is $2 \times 10^{-4}$ and is multiplied by 0.8 at epochs 100, 200, and 300.

We design two tests with increasing difficulty. The first contains only random noise and checks the basic denoising ability. The second adds coupling noise and represents the more complex conditions found in field DAS data. We then use the second test to examine how the results evolve during training.

\subsection{Random noise}

\begin{figure*}[!htb]
\centering
\includegraphics[width=\textwidth]{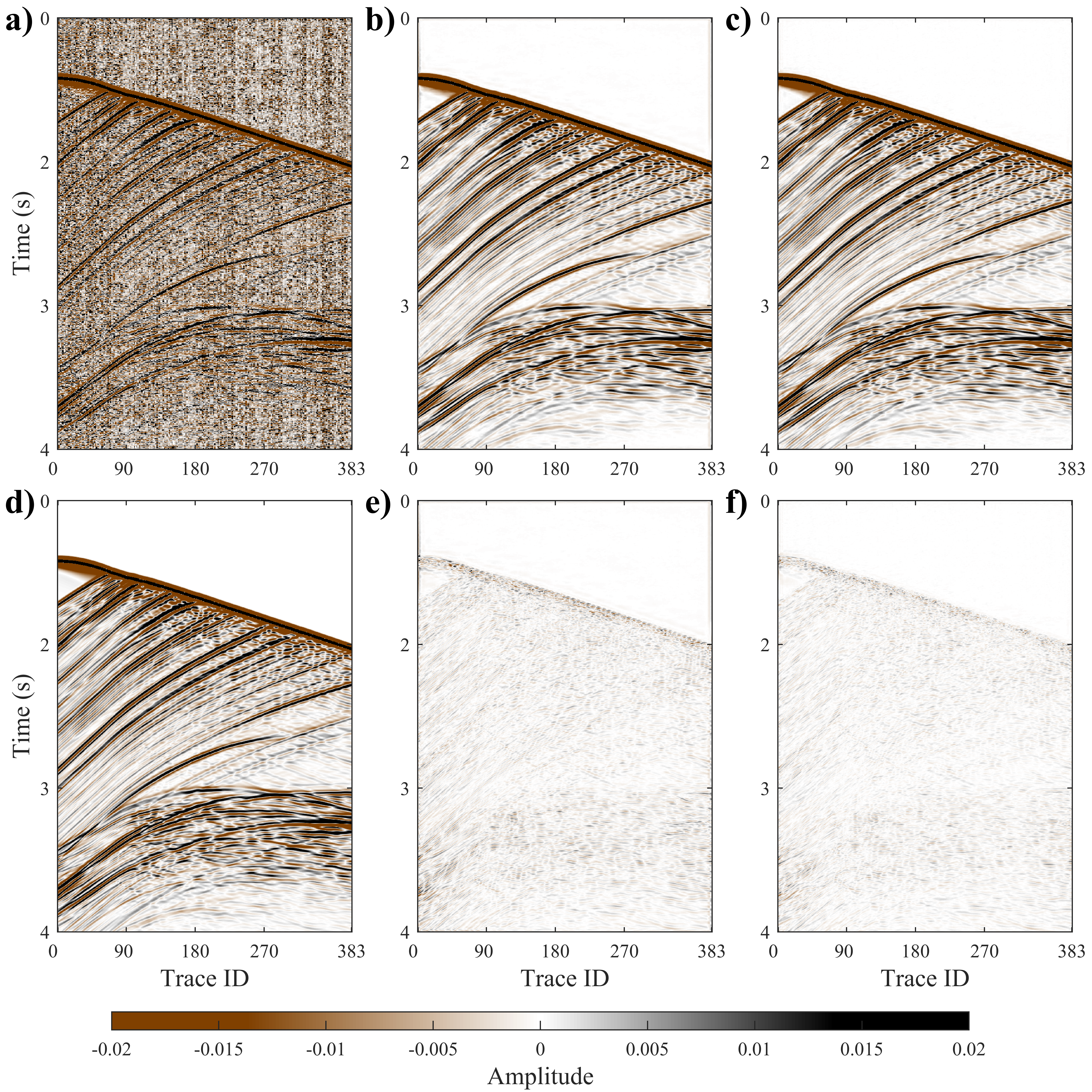}
\caption{Synthetic data with random noise. (a) Noisy data. Denoised results of (b) IDR and (c) MTIDR. (d) Clean data. Errors of (e) IDR and (f) MTIDR.}
\label{fig2}
\end{figure*}

\begin{figure*}[!htb]
\centering
\includegraphics[width=\textwidth]{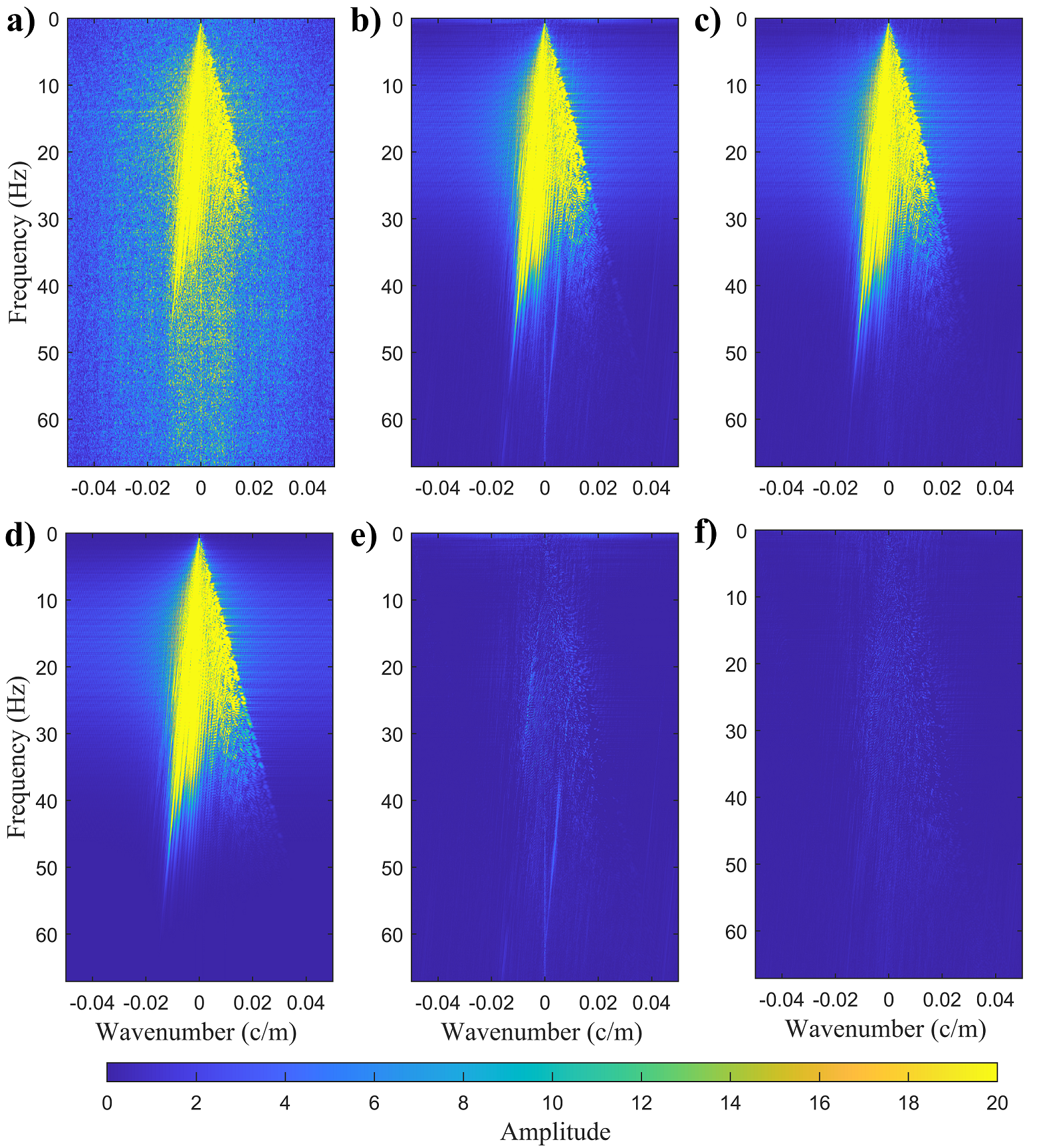}
\caption{FK spectra of the data in Figure~\ref{fig2}. (a) Noisy data. Denoised results of (b) IDR and (c) MTIDR. (d) Clean data. Spectral errors of (e) IDR and (f) MTIDR.}
\label{fig3}
\end{figure*}

Figure~\ref{fig2} shows the results for the data with random noise. The noisy data in Figure~\ref{fig2}a have an SNR of 14.22 dB. Both methods remove most of the noise (Figures~\ref{fig2}b and \ref{fig2}c), and their error sections contain minor coherent energy (Figures~\ref{fig2}e and \ref{fig2}f). The SNR increases to 30.32 dB for IDR and to 33.10 dB for MTIDR, and the MAE of MTIDR decreases by approximately 26\%  (Table~\ref{tab1}). The FK spectra in Figure~\ref{fig3} lead to the same conclusion, the MTIDR is closer to that of the clean data, and its error is smaller. In this simple case, these results demonstrate that MTIDR outperforms IDR, achieving a higher SNR, a lower MAE, and a more accurate FK spectrum. Its performance on more complex noisy data will be further verified in the subsequent tests.

\subsection{Random and coupling noise}

\begin{figure*}[!htb]
\centering
\includegraphics[width=\textwidth]{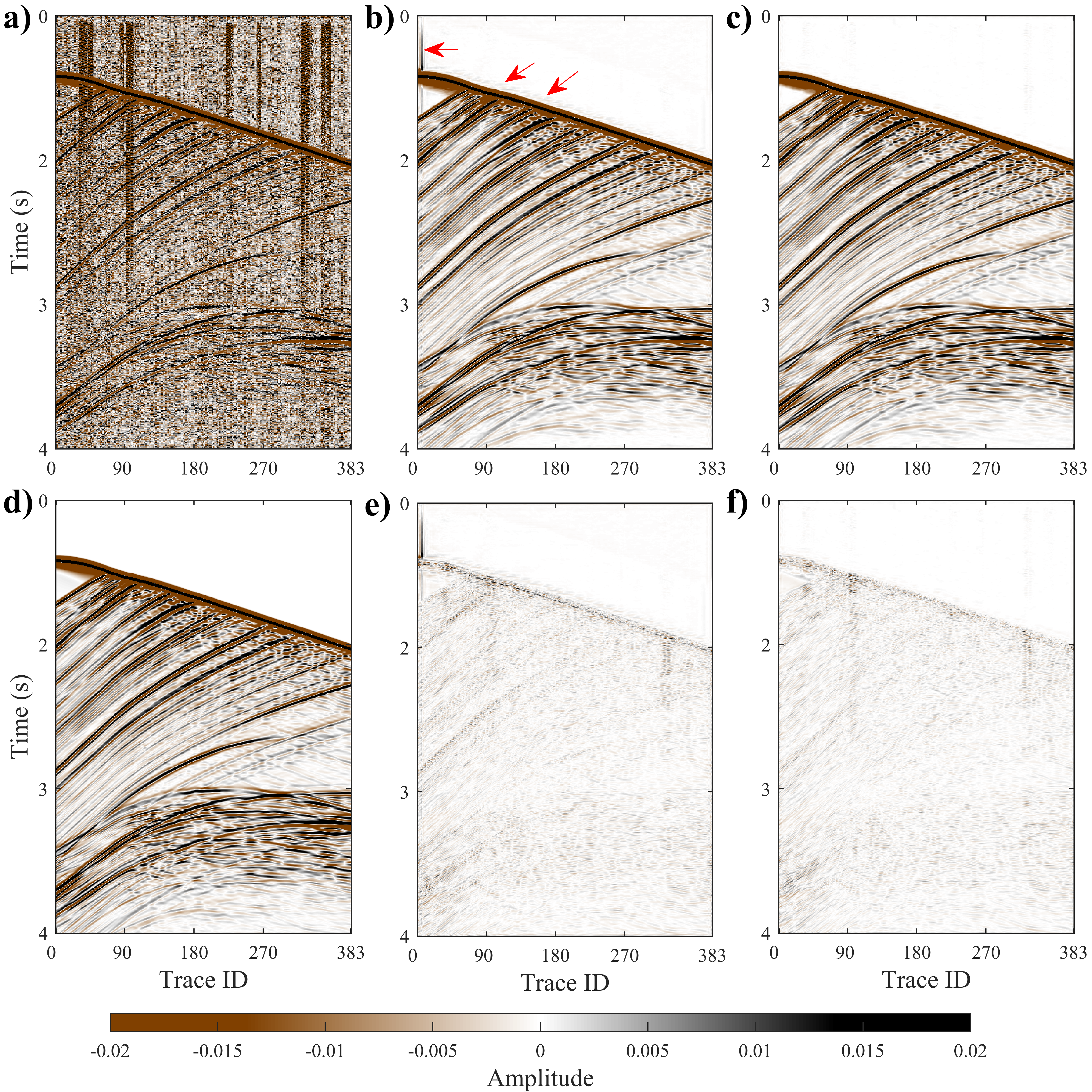}
\caption{Synthetic data with random and coupling noise. (a) Noisy data. Denoised results of (b) IDR and (c) MTIDR. (d) Clean data. Errors of (e) IDR and (f) MTIDR. The red arrows mark residual coupling noise.}
\label{fig4}
\end{figure*}

\begin{figure*}[!htb]
\centering
\includegraphics[width=\textwidth]{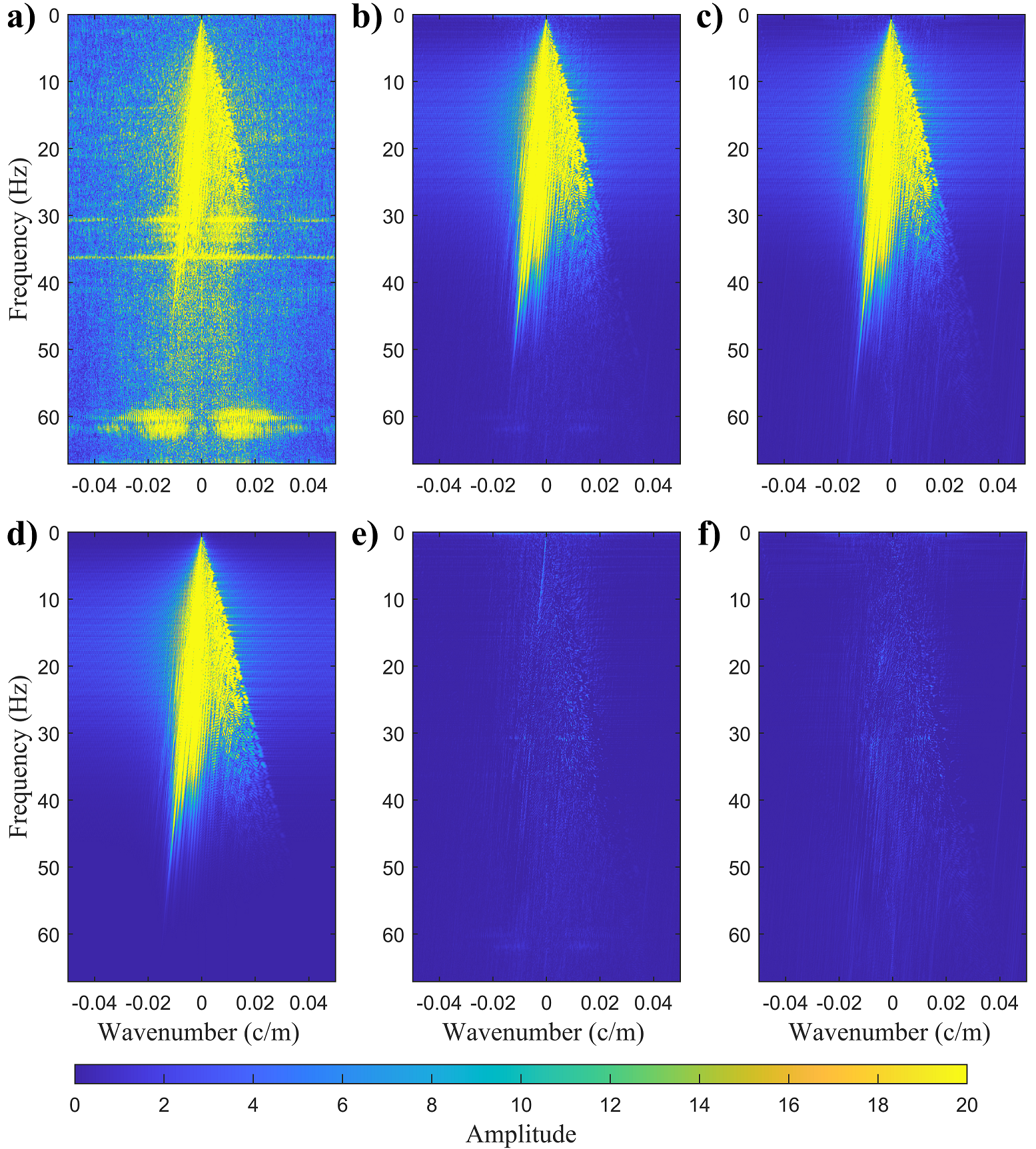}
\caption{FK spectra of the data in Figure~\ref{fig4}. (a) Noisy data. Denoised results of (b) IDR and (c) MTIDR. (d) Clean data. Spectral errors of (e) IDR and (f) MTIDR.}
\label{fig5}
\end{figure*}

The coupling noise is extracted from the field DAS VSP record (Figure~\ref{fig7}a) by EMD, and its high-order components are inserted at several trace positions. Compared with the random noise data test, only the number of training samples and the batch size are different here, which are 1305 and 16, respectively. The resulting noisy data have an SNR of 8.93 dB (Figure~\ref{fig4}a). IDR leaves residual noise at the positions marked by the red arrows in Figure~\ref{fig4}b, whereas MTIDR removes it (Figure~\ref{fig4}c). The error sections show a second difference. The error of IDR contains more first-arrival energy (Figure~\ref{fig4}e), which means that part of the strong signal is removed together with the coupling noise. The error of MTIDR is weaker and more uniform (Figure~\ref{fig4}f). As listed in Table~\ref{tab1}, MTIDR improves the SNR from 30.15 to 32.08 dB and reduces the MAE from $9.02 \times 10^{-4}$ to $7.31 \times 10^{-4}$. In the FK domain, the spectral error of MTIDR shows less energy loss at low frequencies (Figure~\ref{fig5}), which indicates that more of the low-frequency signal is preserved.

\begin{table}[!htb]
\centering
\caption{SNR and MAE of the synthetic examples.}
\label{tab1}
\begin{tabular}{lcccccc}
\toprule
\multirow{2}{*}{Noise} & \multicolumn{3}{c}{SNR (dB)} & \multicolumn{3}{c}{MAE} \\
\cmidrule(lr){2-4} \cmidrule(lr){5-7}
 & Noisy & IDR & MTIDR & Noisy & IDR & MTIDR \\
\midrule
Random & 14.22 & 30.32 & \textbf{33.10} & $6.80 \times 10^{-3}$ & $9.04 \times 10^{-4}$ & $\mathbf{6.66 \times 10^{-4}}$ \\
Random and coupling & 8.93 & 30.15 & \textbf{32.08} & $9.10 \times 10^{-3}$ & $9.02 \times 10^{-4}$ & $\mathbf{7.31 \times 10^{-4}}$ \\
\bottomrule
\end{tabular}
\end{table}

\subsection{Evolution during training}

\begin{figure*}[!htb]
\centering
\includegraphics[width=\textwidth]{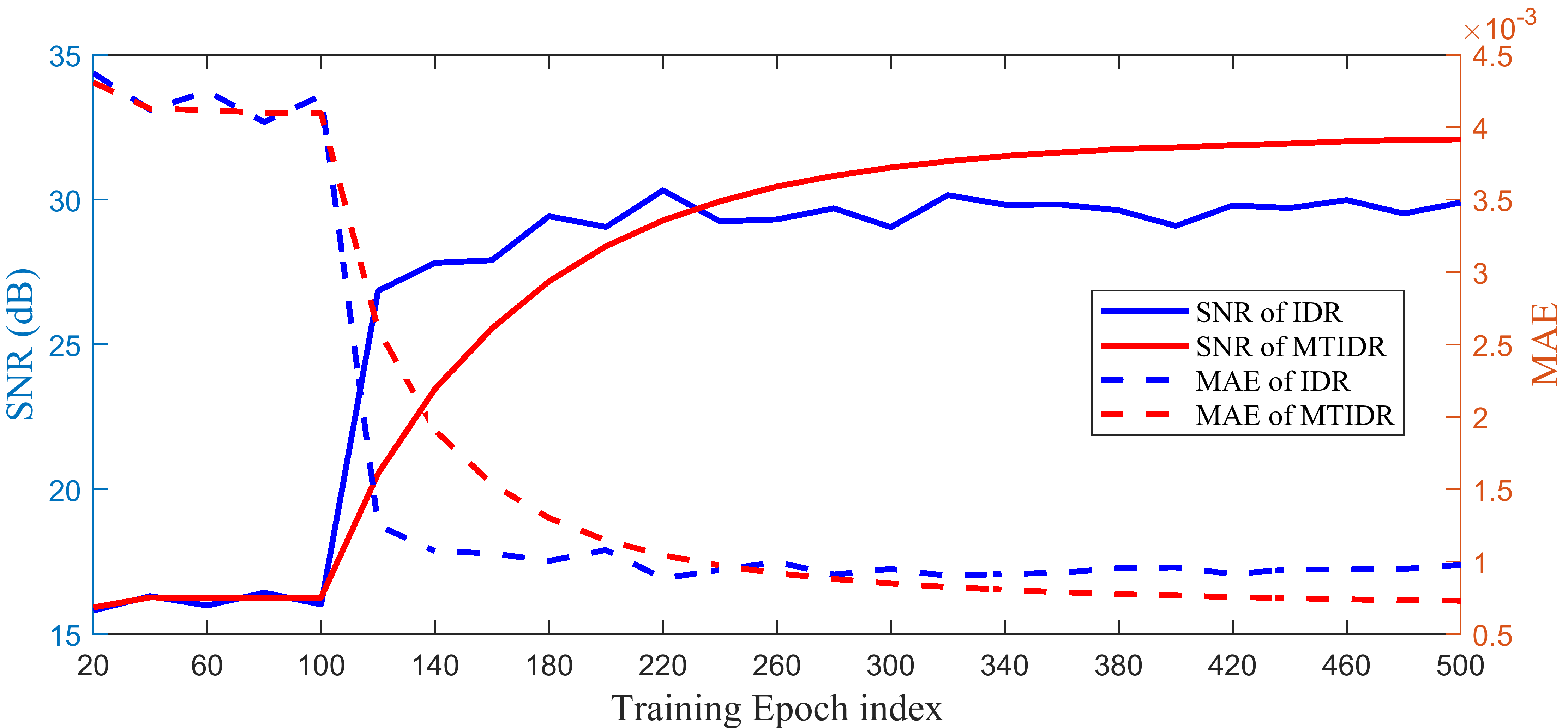}
\caption{SNR (solid lines) and MAE (dashed lines) of IDR (blue) and MTIDR (red) during training on the synthetic data with random and coupling noise. Refinement starts at epoch 100.}
\label{fig6}
\end{figure*}

The results above are taken at the end of training. In practice, the quality of the result at the final epoch is only part of the story, because field data provide no reference for choosing the epoch at which to stop. We therefore evaluate both methods every 20 epochs on the data with random and coupling noise. Figure~\ref{fig6} shows the SNR and MAE curves.

During warm-up, the two methods behave the same, and the SNR stays around 16 dB. This is expected because the target in this stage is the noisy data itself. Once refinement starts at epoch 100, the two curves separate. The SNR of IDR exhibits noticeable oscillations as training progresses and lacks a stable plateau. Its MAE shows a mirrored unstable trend, oscillating significantly in the late stage of training. These are the symptoms of the error accumulation described in the method section, where errors in the hard-copied teacher are fed back into later pseudo-labels. The curves of MTIDR, in contrast, rise smoothly and then remain nearly flat at about 32 dB. In the refinement stage, MTIDR consistently maintains a higher SNR and a lower MAE than IDR after epoch 220. A practical consequence follows. With MTIDR, stopping at any epoch late in training gives almost the same result, which matters for field data, where the stopping epoch cannot be tuned.

\section{FIELD DATA EXAMPLES}

The synthetic tests show that MTIDR improves the results under complex noise and makes training more stable. We now apply it to three field DAS datasets: a DAS VSP record and two records from the Utah FORGE site, one with relatively strong signals and one with weak signals. Together, they cover different noise types and SNR levels.

Field data have no clean reference, so we evaluate the results in three ways. The removed noise, that is, the difference between the noisy and the denoised data, should contain no coherent events if the signal is preserved. The FK spectra show whether noise and signal are separated in frequency and wavenumber. For a quantitative comparison, following \cite{lv2022ade}, we estimate the SNR from the ratio of root-mean-square (rms) amplitudes in a signal window $\Omega_{s}$ and a noise window $\Omega_{n}$:
\begin{equation}
\mathrm{SNR}_{\mathrm{w}} = 20 \log_{10} \frac{\sqrt{\frac{1}{|\Omega_{s}|} \sum_{(i,j) \in \Omega_{s}} \hat{s}_{ij}^{2}}}{\sqrt{\frac{1}{|\Omega_{n}|} \sum_{(i,j) \in \Omega_{n}} \hat{s}_{ij}^{2}}},
\label{eq15}
\end{equation}
where $|\Omega_{s}|$ and $|\Omega_{n}|$ are the numbers of samples in the two windows. The same windows are used for the noisy data and for both denoised results. Because $\mathrm{SNR}_{\mathrm{w}}$ depends on where the windows are placed, we treat it as a relative measure for comparing methods on the same record, and we complement it with the removed noise and the FK spectra. The values for all three datasets are listed in Table~\ref{tab2}.

\subsection{DAS VSP data}

\begin{figure*}[!htb]
\centering
\includegraphics[width=\textwidth]{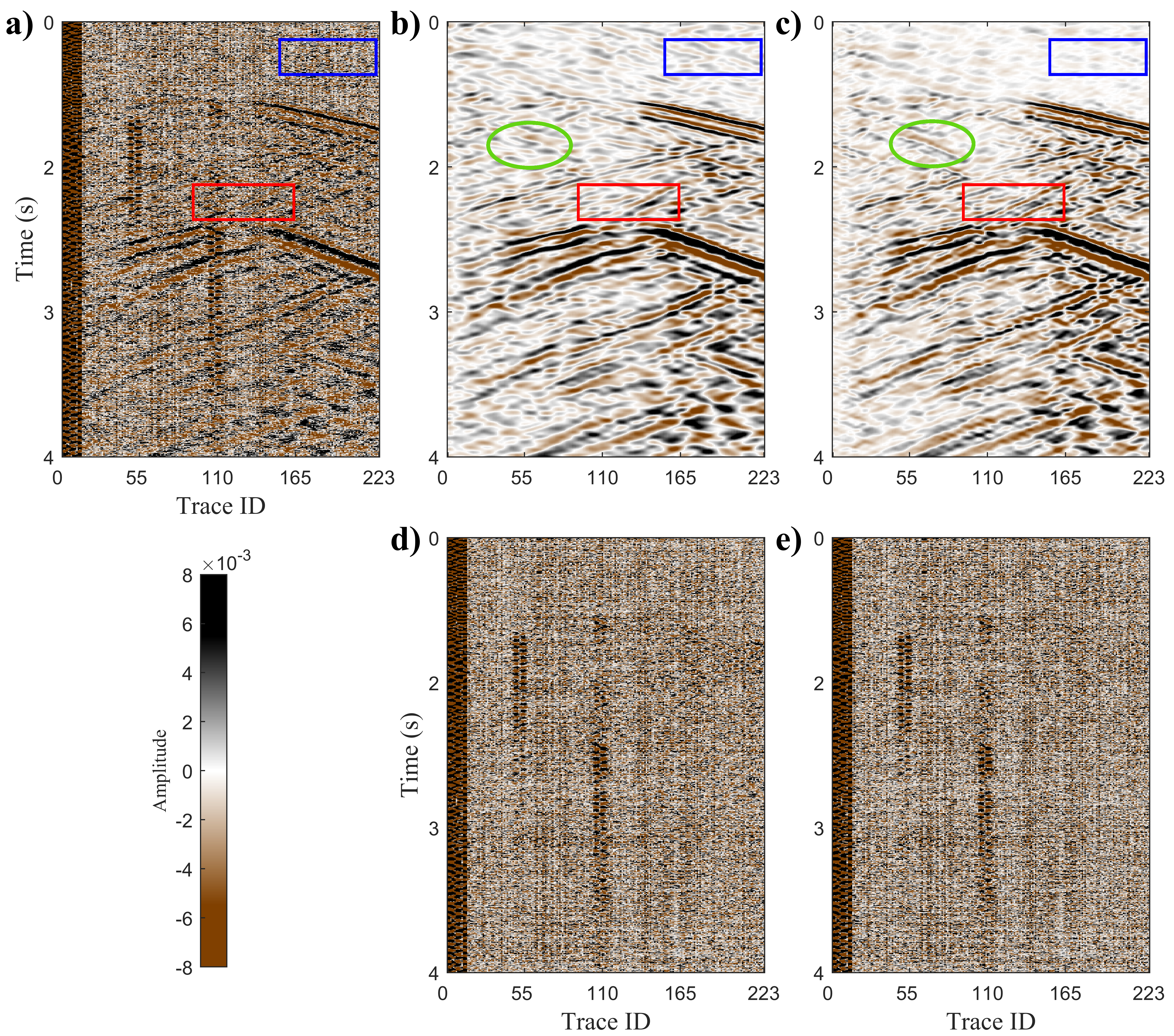}
\caption{Field DAS VSP data. (a) Noisy data. Denoised results of (b) IDR and (c) MTIDR. Noise removed by (d) IDR and (e) MTIDR. The red and blue rectangles mark the signal and noise windows used to compute $\mathrm{SNR}_{\mathrm{w}}$. The red arrows mark signal leakage.}
\label{fig7}
\end{figure*}

The first field dataset is a DAS VSP record with 228 traces and 1024 time samples. The trace spacing is 10 m, and the sampling interval is 4 ms. The record is heavily contaminated by random noise and by coupling noise, which appears as ringing on several traces (Figure~\ref{fig7}a). A total of 580 samples are used for training. Both methods are trained for 400 epochs, of which the first 100 epochs form the warm-up stage. The batch size is 16. The noise level $\alpha$ is drawn from $[0.7, 1.2]$. The initial learning rate is $2 \times 10^{-4}$ and is multiplied by 0.8 at epochs 100, 200, and 300.

\begin{figure*}[!htb]
\centering
\includegraphics[width=\textwidth]{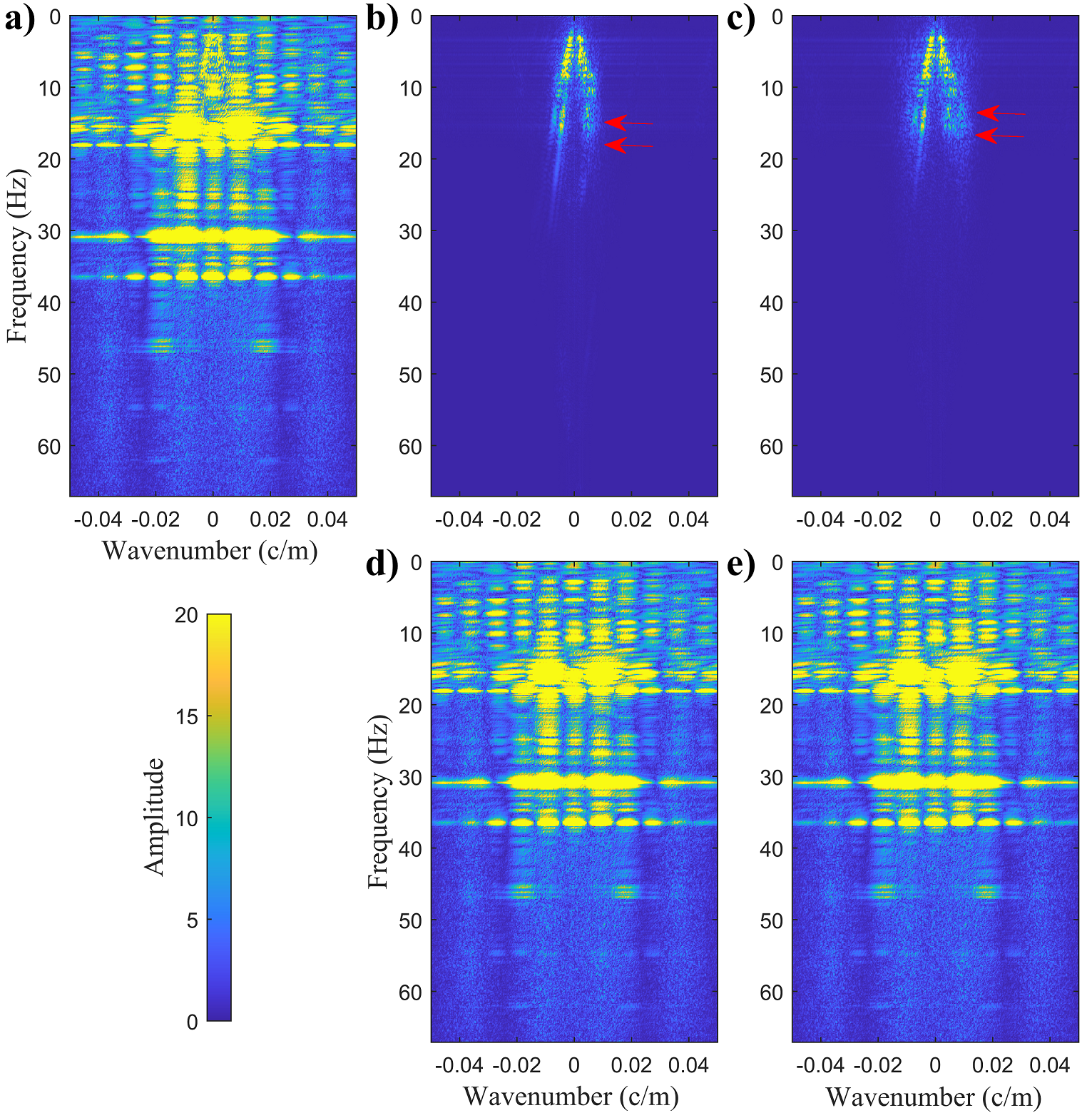}
\caption{FK spectra of the data in Figure~\ref{fig7}. (a) Noisy data. Denoised results of (b) IDR and (c) MTIDR. Noise removed by (d) IDR and (e) MTIDR.}
\label{fig8}
\end{figure*}

Figures~\ref{fig7}b and \ref{fig7}c show the denoised results. Both methods remove the random noise and the coupling noise. The difference lies in the weak reflections. Inside the red rectangle and the green ellipse, the events in the MTIDR result have stronger amplitudes and better lateral continuity. The FK spectra in Figure~\ref{fig8} confirms this observation. The spectrum of the MTIDR result retains more energy in the signal band marked by the red arrows (Figures~\ref{fig8}b and \ref{fig8}c).

For the quantitative comparison, we place the signal window in the red rectangle and the noise window in the blue rectangle of Figure~\ref{fig7}. The $\mathrm{SNR}_{\mathrm{w}}$ is 1.76 dB for the noisy data, 7.89 dB for IDR, and 14.39 dB for MTIDR. The gain of 6.5 dB over IDR is much larger than in the synthetic tests. It mainly reflects the stronger signal amplitudes that MTIDR preserves in the signal window, as well as its more effective noise suppression in the noise window.

\begin{figure*}[!htb]
\centering
\includegraphics[width=\textwidth]{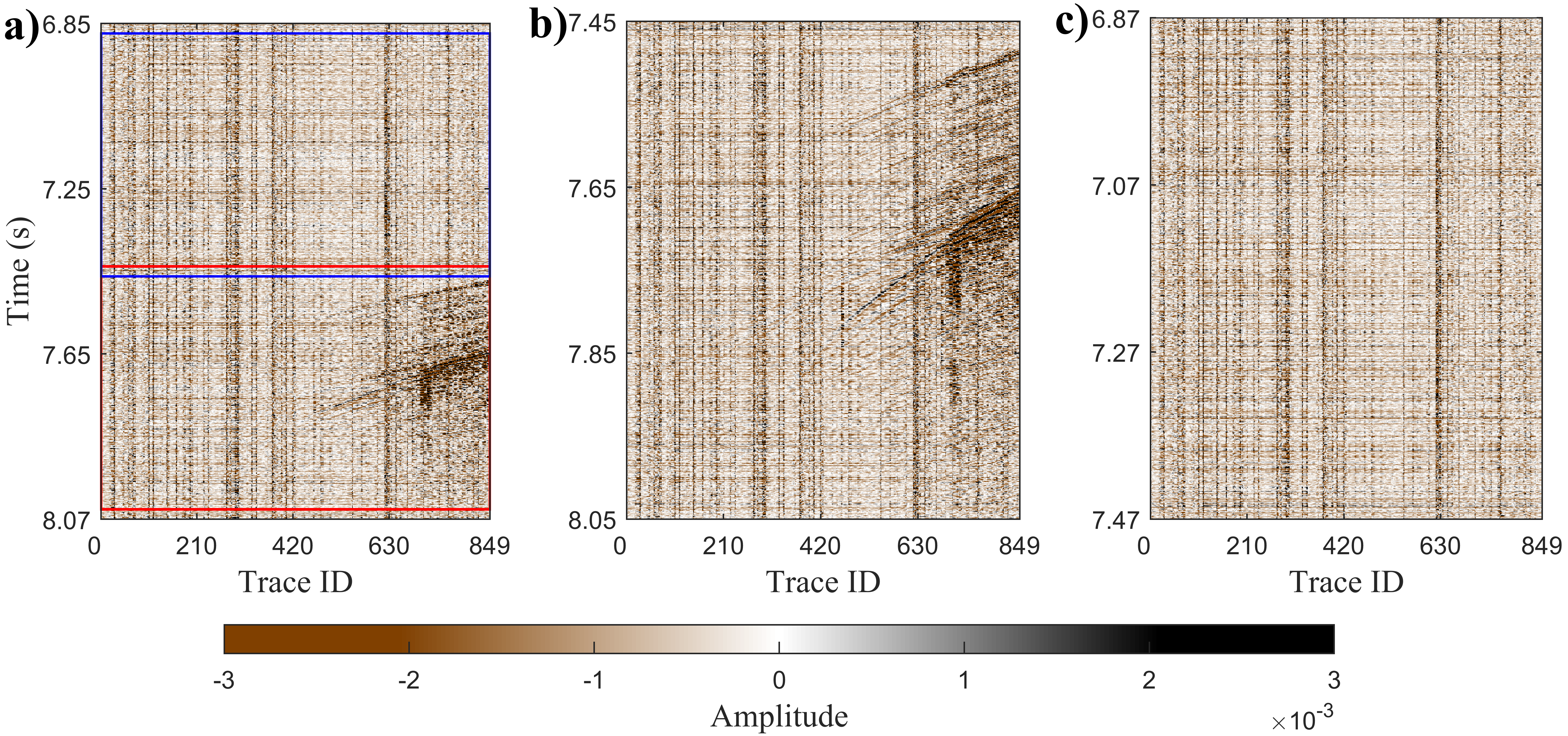}
\caption{FORGE record with strong signals. (a) Noisy record. (b) Target data, taken from the red rectangle in (a). (c) Noise used for training, taken from the blue rectangle in (a).}
\label{fig9}
\end{figure*}

\begin{figure*}[!htb]
\centering
\includegraphics[width=\textwidth]{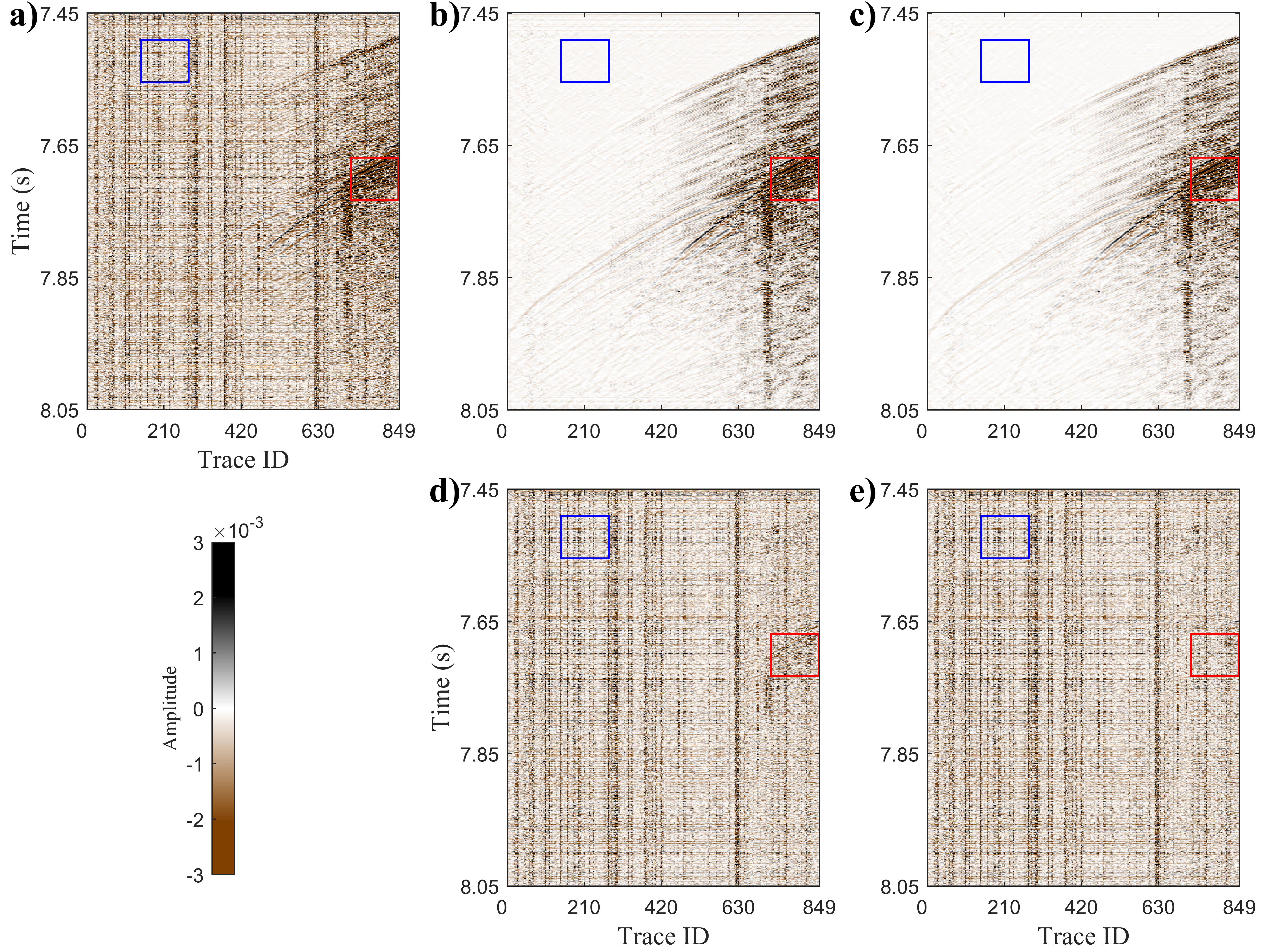}
\caption{FORGE record with strong signals. (a) Noisy data. Denoised results of (b) IDR and (c) MTIDR. Noise removed by (d) IDR and (e) MTIDR. The red and blue rectangles mark the signal and noise windows used to compute $\mathrm{SNR}_{\mathrm{w}}$.}
\label{fig10}
\end{figure*}

\subsection{FORGE data with strong signals}

The next two datasets are derived from the DAS records acquired at well 78B-32 of the Utah FORGE site. The channel spacing is 1 m, and the sampling interval is 0.5 ms. The SNR varies considerably from one record to another, so we select two records with clearly different signal strengths. Unlike the VSP record, these data contain strong horizontal and vertical coherent noise in addition to random noise.

Figure~\ref{fig9}a shows the first record. The part inside the red rectangle contains the signal and is the target of denoising (Figure~\ref{fig9}b). The part inside the blue rectangle lies before the first arrivals and contains only noise. We use it as the noise sample $\mathbf{n}_{\mathrm{e}}$ for training (Figure~\ref{fig9}c), so that the training noise has the same character as the noise in the target data. A total of 782 samples are used for training. Both methods are trained for 400 epochs, of which the first 100 epochs form the warm-up stage.  The batch size is 16. The noise level $\alpha$ is drawn from $[0.5, 1.0]$. The initial learning rate is $2 \times 10^{-4}$ and is multiplied by 0.8 at epochs 100, 200, and 300.

\begin{figure*}[!htb]
\centering
\includegraphics[width=\textwidth]{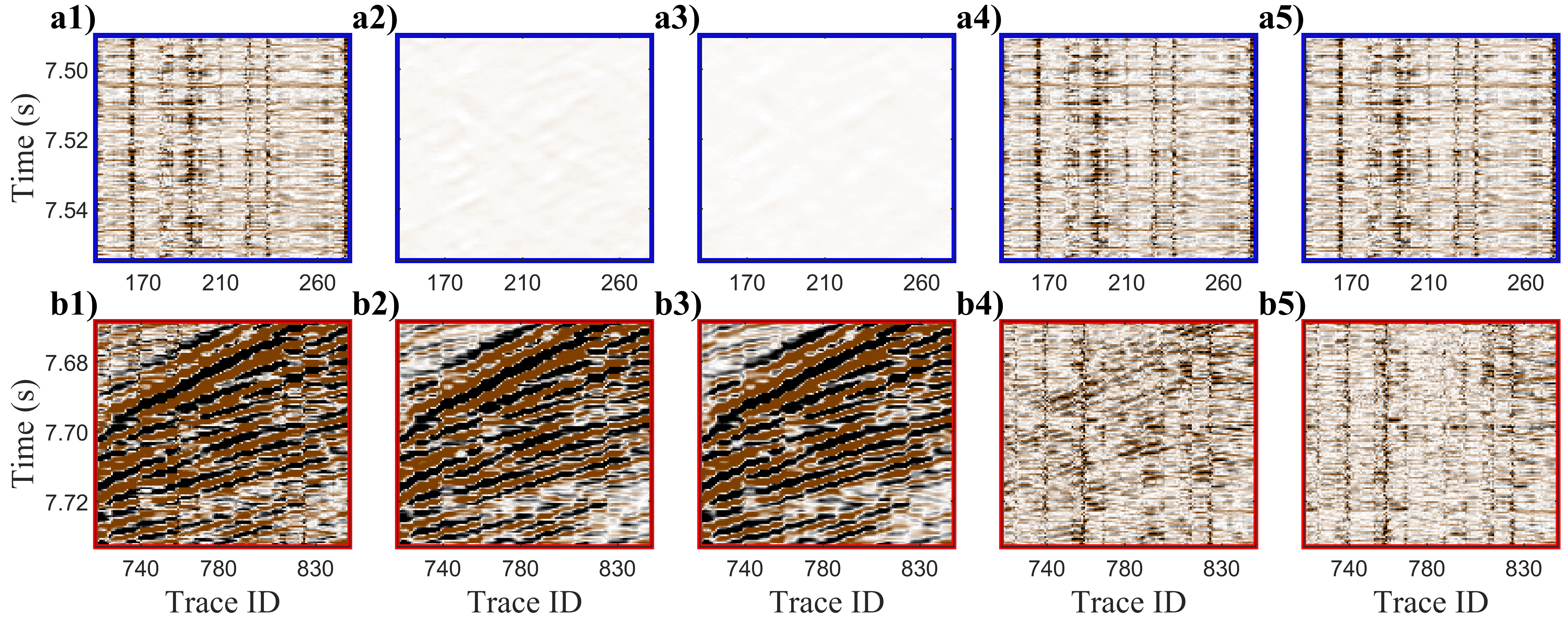}
\caption{Zoom-in views of the blue noise windows (top row, a1--a5) and the red signal windows (bottom row, b1--b5) in Figure~\ref{fig10}. From left to right, the subfigures show the original data, the denoised results by IDR and MTIDR, and their corresponding removed noise, respectively.}
\label{fig11}
\end{figure*}

\begin{figure*}[!htb]
\centering
\includegraphics[width=\textwidth]{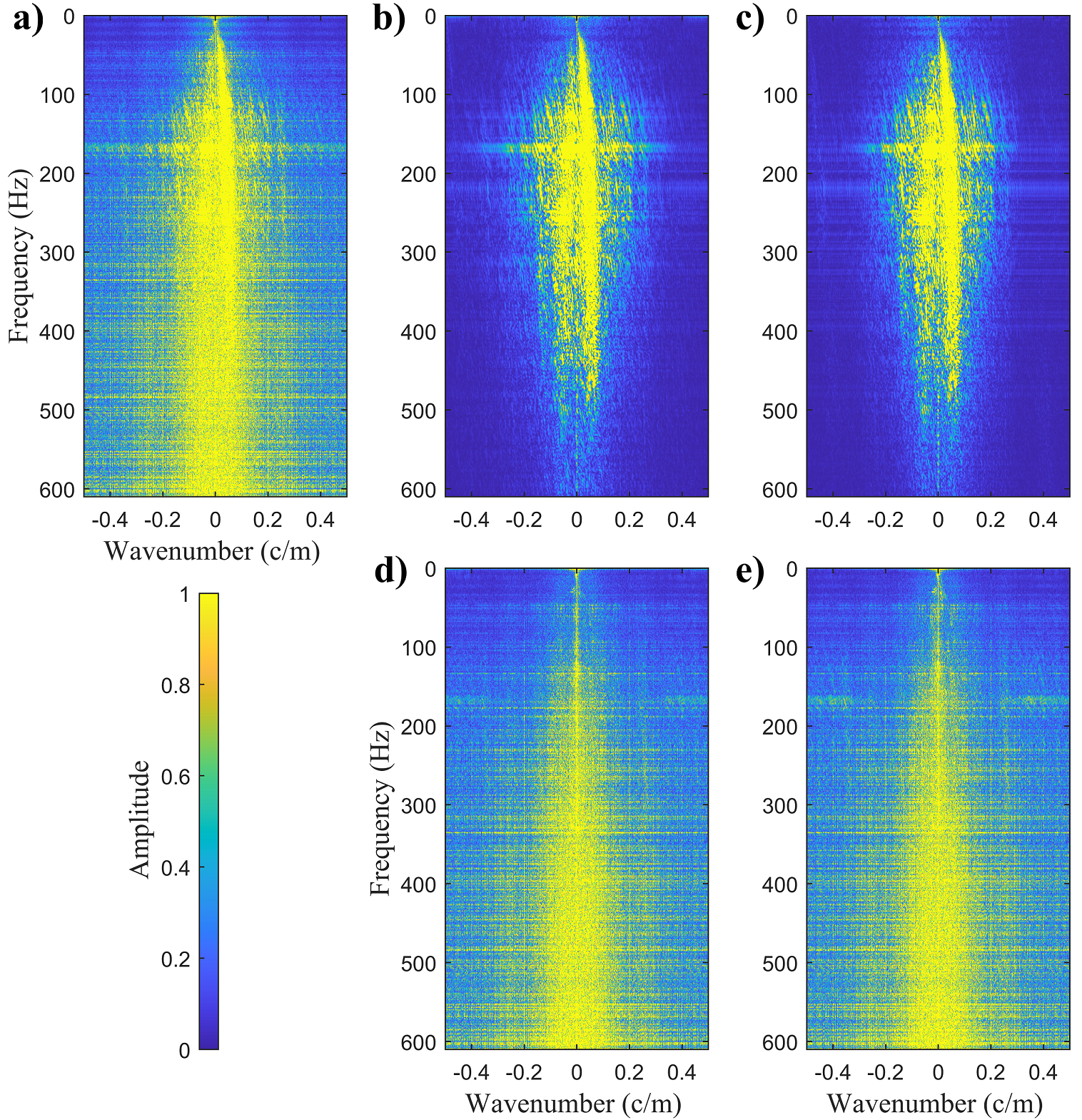}
\caption{FK spectra of the data in Figure~\ref{fig10}. (a) Noisy data. Denoised results of (b) IDR and (c) MTIDR. Noise removed by (d) IDR and (e) MTIDR.}
\label{fig12}
\end{figure*}

Figure~\ref{fig10} shows the results. Both methods suppress the random noise and the horizontal and vertical coherent noise, and the events are clearly visible in both results (Figures~\ref{fig10}b and \ref{fig10}c). The removed noise again reveals the difference. Near the strong events in the lower right, marked by the red rectangles, the noise removed by IDR contains signal (Figure~\ref{fig10}d), whereas the noise removed by MTIDR does not (Figure~\ref{fig10}e). This advantage can be observed more clearly in the zoomed-in views of the red signal window and the blue noise window (Figure~\ref{fig11}). The $\mathrm{SNR}_{\mathrm{w}}$ increases from 10.44 dB for the noisy data to 30.61 dB for IDR and 32.49 dB for MTIDR. In the FK domain, the noise in the original record overlaps the signal over a wide band (Figure~\ref{fig12}a). After denoising, the signal energy is concentrated below about 500 Hz, and its band is clearly defined (Figures~\ref{fig12}b and \ref{fig12}c).

\subsection{FORGE data with weak signals}

\begin{figure*}[!htb]
\centering
\includegraphics[width=\textwidth]{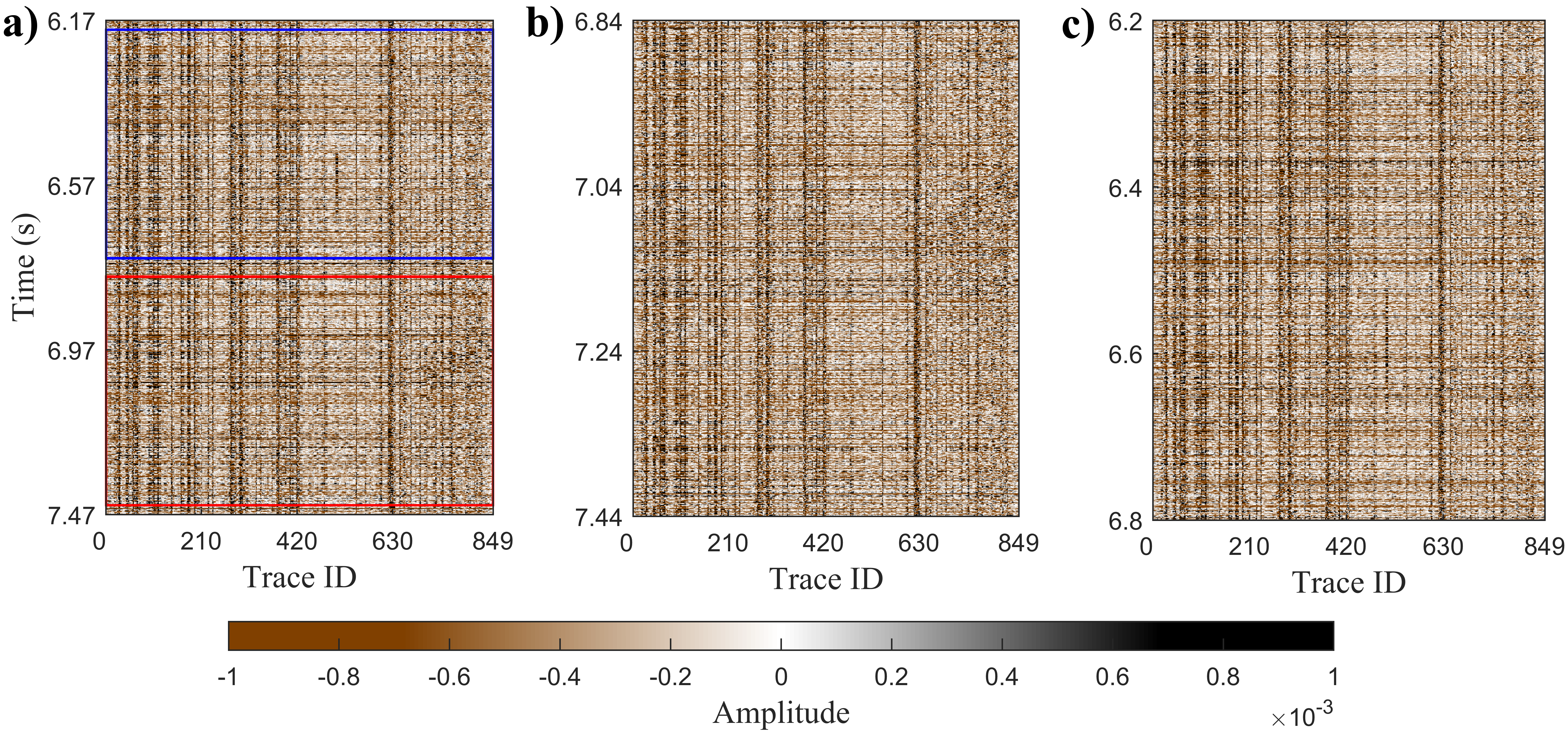}
\caption{FORGE record with weak signals. (a) Noisy record. (b) Target data, taken from the red rectangle in (a). (c) Noise used for training, taken from the blue rectangle in (a). During fine-tuning, noise patches are drawn at random from this noise and from the noise in Figure~\ref{fig9}c.}
\label{fig13}
\end{figure*}

The last example is the most challenging. The signals in this FORGE record are much weaker than in the previous one, and continuous events can hardly be recognized in the raw data (Figure~\ref{fig13}a). Because the noise in this record has the same character as that in the previous record, we do not train the networks from scratch but fine-tune the IDR and MTIDR models trained on the record with strong signals. The target data are selected in the same way as before (Figure~\ref{fig13}b) and divided into 782 patches of $128 \times 128$ samples. The noise patches are drawn at random from two noise records: the noise of this record (Figure~\ref{fig13}c) and the noise of the previous record (Figure~\ref{fig9}c). The second record is needed because the target data contain strong noise bursts on a few traces that are absent from the noise of this record. When only that noise is used, the bursts are not represented in the noise samples and are preserved as signal. Fine-tuning runs for 100 epochs without warm-up, so that the pre-trained network serves as the teacher from the first epoch. The learning rate is fixed at $5 \times 10^{-5}$, $\beta_{\max}$ is 0.99 for MTIDR, and the other parameters are the same as for the FORGE data with strong signals.

\begin{figure*}[!htb]
\centering
\includegraphics[width=\textwidth]{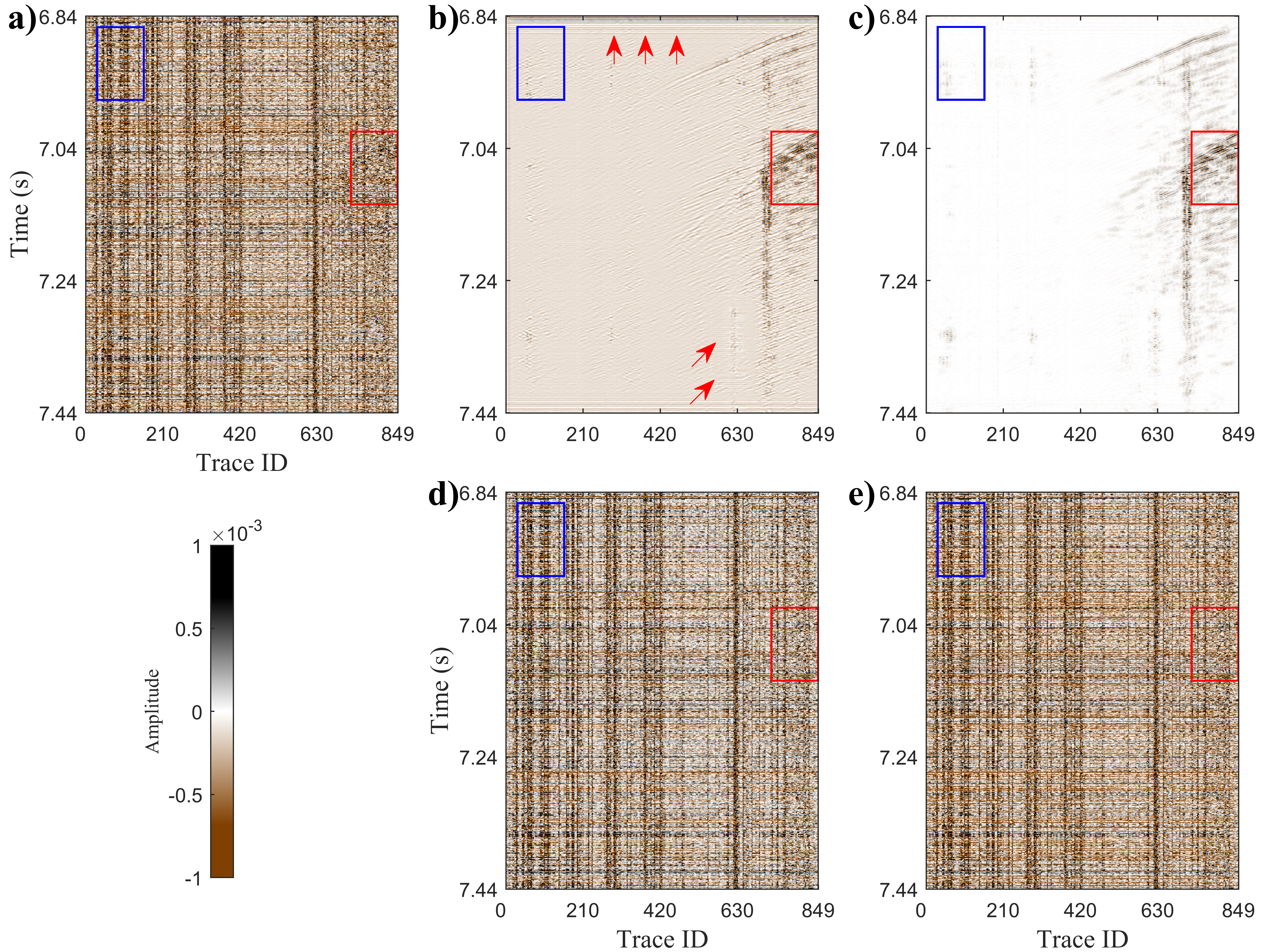}
\caption{FORGE record with weak signals. (a) Noisy data. Denoised results of (b) IDR and (c) MTIDR. Noise removed by (d) IDR and (e) MTIDR. The red and blue rectangles mark the signal and noise windows used to compute $\mathrm{SNR}_{\mathrm{w}}$. The red arrows mark residual vertical noise.}
\label{fig14}
\end{figure*}

\begin{figure*}[!htb]
\centering
\includegraphics[width=\textwidth]{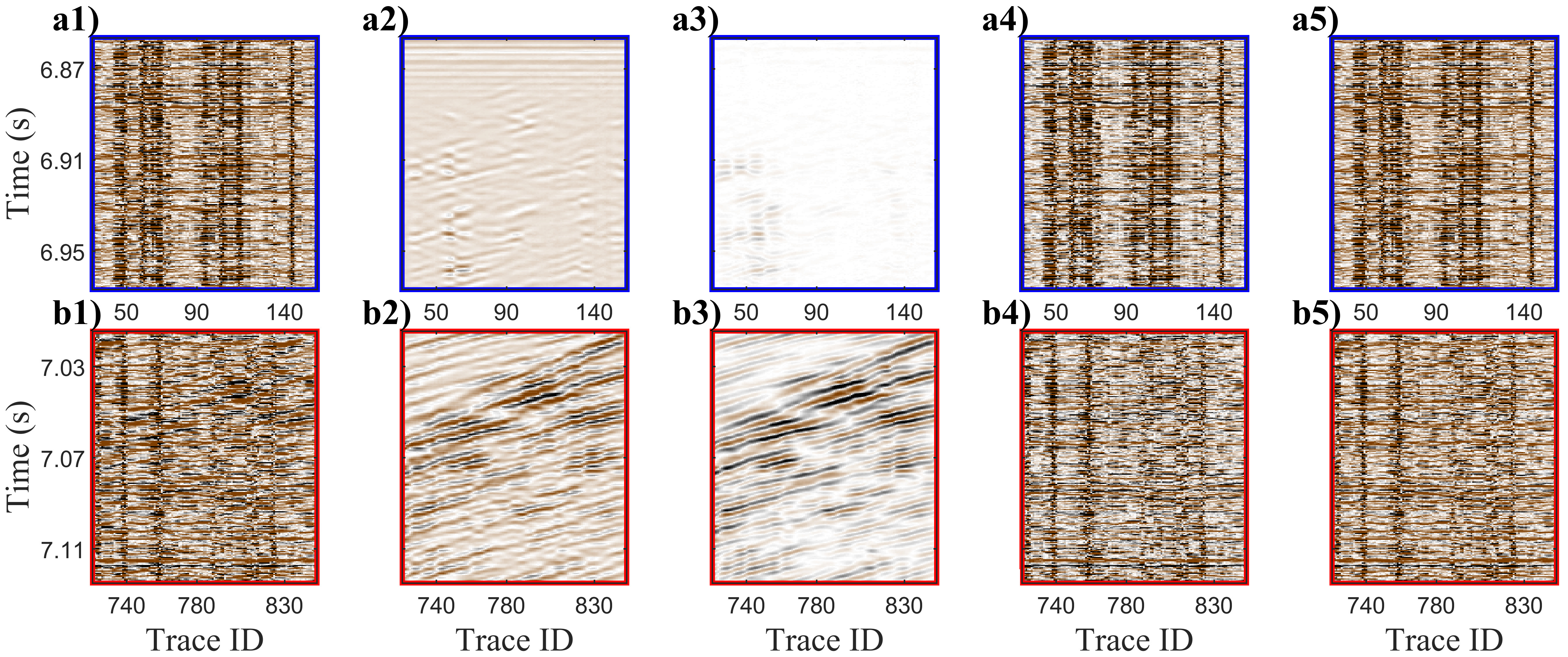}
\caption{Zoom-in views of the blue noise windows (top row, a1--a5) and the red signal windows (bottom row, b1--b5) in Figure~\ref{fig14}. From left to right, the subfigures show the original data, the denoised results by IDR and MTIDR, and their corresponding removed noise, respectively.}
\label{fig15}
\end{figure*}

\begin{figure*}[!htb]
\centering
\includegraphics[width=\textwidth]{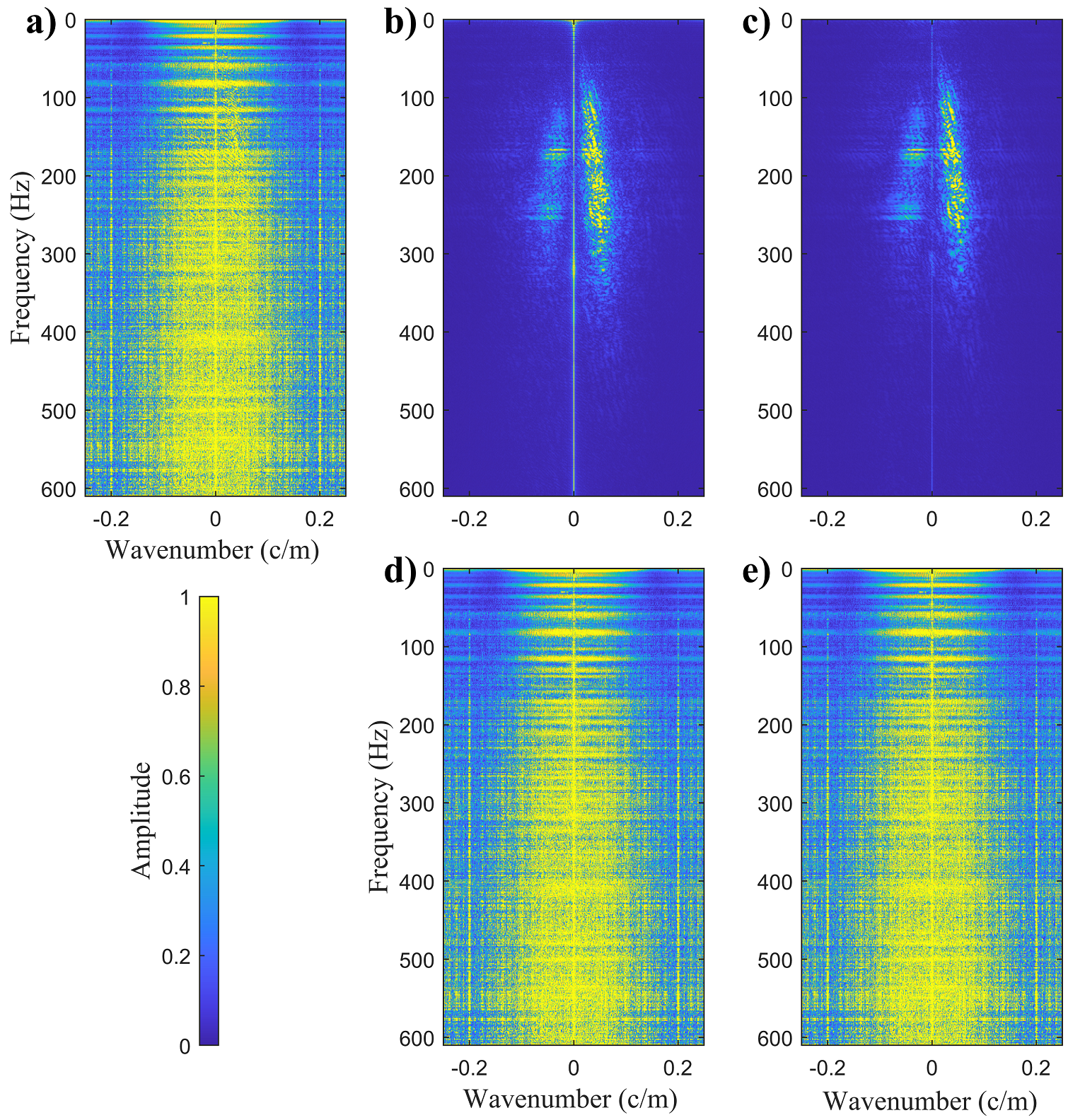}
\caption{FK spectra of the data in Figure~\ref{fig13}. (a) Noisy data. Denoised results of (b) IDR and (c) MTIDR. Noise removed by (d) IDR and (e) MTIDR.}
\label{fig16}
\end{figure*}

Figure~\ref{fig14} shows the results, arranged as in Figure~\ref{fig10}. Both methods recover the weak events that are hidden in the raw data.The $\mathrm{SNR}_{\mathrm{w}}$ increases from $-2.34$ dB to 6.28 dB for IDR and to 19.42 dB for MTIDR, indicating a significant improvement in signal quality achieved by MTIDR. The sections show a clearer difference. The IDR result still contains obvious background noise, and strong lateral noise, marked by the red arrows in Figure~\ref{fig14}b. This noise is almost completely removed by MTIDR (Figure~\ref{fig14}c). 
Similarly, the enlarged views of the noise and signal windows (Figure~\ref{fig15}) further demonstrate the superiority of MTIDR, which yields a cleaner denoised result and better preserves the continuity of the events, recovering the weak signals. The FK spectra in Figure~\ref{fig16} lead to the same observation. After IDR denoising, part of the lateral horizontal noise remains, manifesting as strong energy at zero wavenumber, while MTIDR separates it more completely. In summary, MTIDR outperforms IDR on this challenging dataset by both effectively suppressing the residual noise and better recovering the weak signals.

\begin{figure*}[!htb]
\centering
\includegraphics[width=\textwidth]{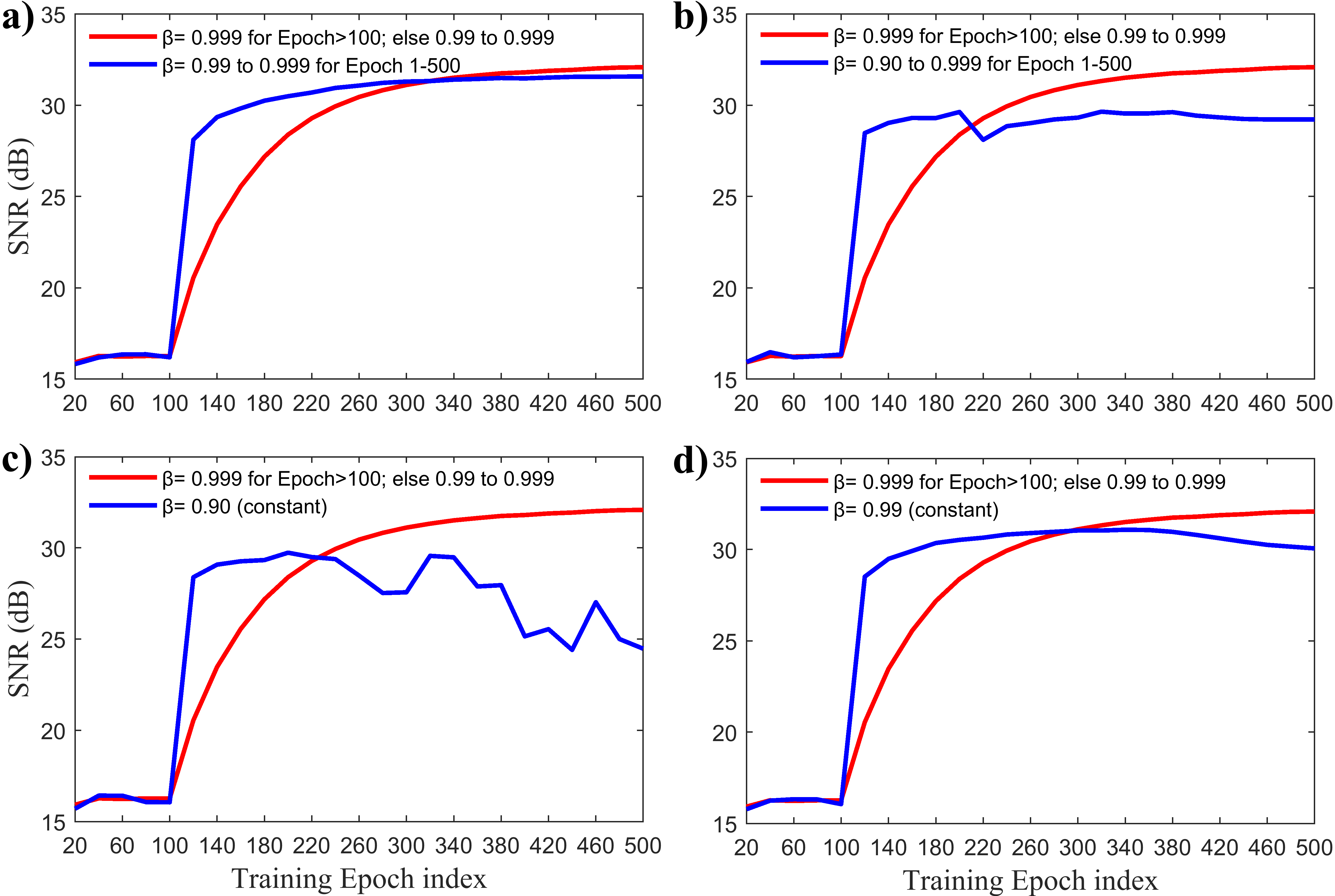}
\caption{SNR during training for different EMA decay schedules. The red curves show the adaptive schedule used in this study, in which $\beta$ increases from 0.99 to 0.999 during warm-up (epochs 1--100) and stays at 0.999 afterward. The blue curves show the alternatives: (a) $\beta$ increases linearly from 0.99 to 0.999 over epochs 1--500, (b) $\beta$ increases linearly from 0.90 to 0.999 over epochs 1--500, (c) $\beta$ is fixed at 0.90, and (d) $\beta$ is fixed at 0.99. In (a) and (b), $\beta$ stays at 0.999 after epoch 400. Refinement starts at epoch 100 in all cases.}
\label{fig17}
\end{figure*}

\begin{figure*}[!htb]
\centering
\includegraphics[width=\textwidth]{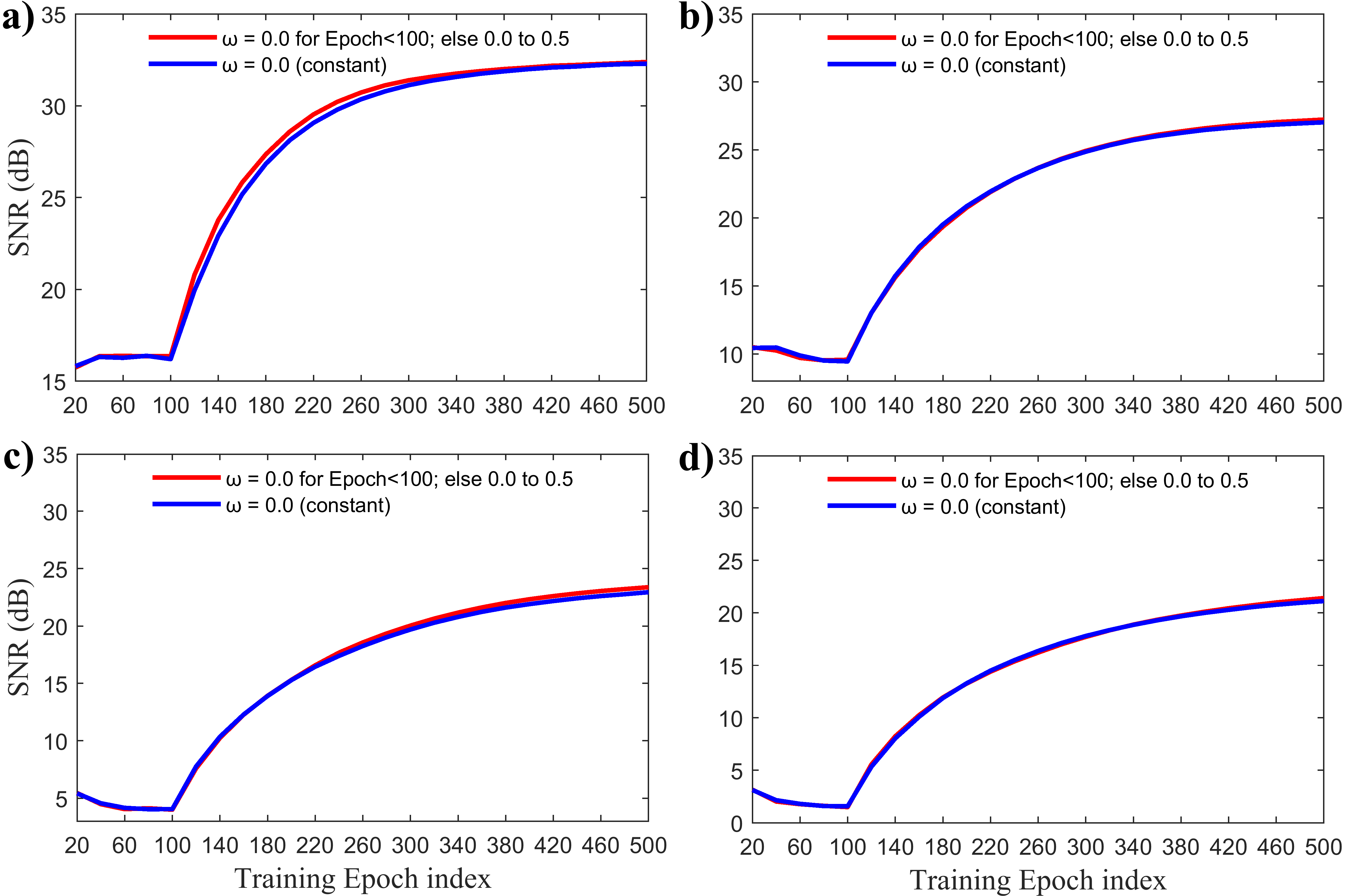}
\caption{SNR during training for different consistency weight schedules under four test datasets with initial SNR levels of (a) 8.93 dB, (b) 3.66 dB, (c) -1.62 dB, and (d) -3.99 dB. The red curves show the schedule used in this study, in which $w = 0$ during warm-up and increases quadratically from 0 to 0.5 during refinement. The blue curves show the baseline where $w$ remains a constant 0 throughout training.}
\label{fig18}
\end{figure*}

\begin{table}[!htb]
\centering
\caption{Window-based SNR ($\mathrm{SNR}_{\mathrm{w}}$, in dB) of the field examples.}
\label{tab2}
\begin{tabular}{lccc}
\toprule
Dataset & Noisy & IDR & MTIDR \\
\midrule
DAS VSP & 1.76 & 7.89 & \textbf{14.39} \\
FORGE, strong signals & 10.44 & 30.61 & \textbf{32.49} \\
FORGE, weak signals & $-2.34$ & 6.28 & \textbf{19.42} \\
\bottomrule
\end{tabular}
\end{table}

Across the three field datasets, MTIDR consistently gives a higher $\mathrm{SNR}_{\mathrm{w}}$ than IDR. Its advantage, however, shows up in different ways. For the DAS VSP record and the FORGE record with strong signals, the main gain is less signal leakage. For the FORGE record with weak signals, it is the more complete removal of strong coherent noise. Both outcomes agree with the synthetic tests, in which MTIDR mainly helps under complex noise conditions.

\section{DISCUSSION}

The examples show that MTIDR outperforms IDR, particularly under complex noise, and that its training is more stable. In this section, we examine where this improvement comes from and what it costs. We first study the two components that MTIDR adds to IDR, the EMA decay schedule and the consistency loss. The ablation experiments use the synthetic data with random and coupling noise (Figure~\ref{fig4}) and the same training settings as before. In each experiment, only one component is changed, and the SNR is evaluated every 20 epochs. We then discuss the computational cost and the limitations of the method.

\subsection{Effect of the EMA decay schedule}

The decay coefficient $\beta$ controls how closely the teacher follows the student. A small $\beta$ keeps the teacher close to the current student, so the pseudo-labels improve quickly but also inherit the fluctuations of the student. A large $\beta$ averages over a longer history. The pseudo-labels then change more slowly, but they are smoother and more reliable. Figure~\ref{fig17} compares the adaptive schedule in equation~\ref{eq7} (red curves) with four alternatives (blue curves). All four alternatives use a smaller $\beta$ than the adaptive schedule during at least part of the refinement stage.

With the adaptive schedule, the SNR rises gradually once refinement starts and keeps increasing until the end of training. The rise is slow at first because a teacher with $\beta = 0.999$ lags behind the student. In return, the curve improves monotonically and shows no sign of degradation, and it reaches the highest final SNR among all the schedules tested.

In Figures~\ref{fig17}a and \ref{fig17}b, $\beta$ increases over epochs 1--500 instead of during warm-up only, so it is still small when refinement begins. In both cases, the SNR jumps sharply at the start of refinement and initially stays above the red curve. It then levels off and is overtaken by the adaptive schedule. When the ramp starts from 0.99, the final SNR is only slightly lower than that of the adaptive schedule, even though $\beta$ eventually reaches 0.999. When the ramp starts from 0.90, the SNR stalls much earlier, and the final gap becomes considerably larger. A fast teacher at the start of refinement therefore gives a quick gain, but the result does not catch up later.

Fixing $\beta$ throughout training shows the same trend more clearly. With $\beta = 0.90$ (Figure~\ref{fig17}c), the SNR reaches its peak early in refinement and then fluctuates while decreasing. This behavior resembles that of IDR in Figure~\ref{fig6}. The resemblance is expected, since a small $\beta$ moves MTIDR toward the hard-copy limit that corresponds to IDR. With $\beta = 0.99$ (Figure~\ref{fig17}d), the strong fluctuations disappear, and the SNR climbs to a level close to that of the adaptive schedule. Afterward, however, it declines slowly, while the adaptive schedule continues to improve. This averaging window is still too short to prevent slow error accumulation over a long refinement.

These tests reveal a trade-off between fast early gains and final accuracy. A smaller $\beta$ during refinement gives a faster start but a lower final SNR and, in the worst cases, degradation late in training. The adaptive schedule converges more slowly, yet it reaches the highest SNR and improves monotonically. This property matters most for field data. Without a clean reference, the stopping epoch cannot be tuned, and a result that peaks and then degrades, as in Figures~\ref{fig17}c and \ref{fig17}d, depends strongly on when training stops.

\subsection{Effect of the consistency loss}

The second component is the consistency loss in equation~\ref{eq11}. Its weight is zero during warm-up and increases quadratically to $w_{\max}$ during refinement (equation~\ref{eq12}). To examine its effect under different noise conditions, we test four synthetic datasets with input SNRs of 8.93, 3.66, $-1.62$, and $-3.99$ dB. These datasets are constructed by adding varying levels of pseudo-random noise to the base data shown Figure~\ref{fig4}(a). Figure~\ref{fig18} compares the proposed schedule (red curves) with training without the consistency loss ($w = 0$, blue curves).We can see that in all four cases, the two curves follow nearly the same trend. The consistency loss does not change how fast the SNR rises after refinement starts, nor where it levels off. It does, however, give a small and consistent gain. The red curve ends slightly above the blue curve in every case, and in the highest-SNR case (Figure~\ref{fig18}a), it also stays slightly ahead during the early part of refinement. This gain persists as the noise becomes stronger, so it is not tied to a particular noise level.

The modest size of the gain can be understood from the training objective. The pseudo-label and the consistency target come from the same teacher, so the task loss already pulls the student toward the teacher output. What the consistency term adds is a second noise realization. It asks the student to give the same prediction as the teacher when the input is corrupted differently, which discourages predictions that depend on the particular noise added in each iteration. The term therefore acts as a mild regularizer rather than as a main source of improvement. Because its benefit is consistent and its cost is small, amounting to one extra forward pass of the teacher per iteration (see the next subsection), we keep it in MTIDR. The improvement of MTIDR over IDR, however, comes mainly from the EMA teacher.

\subsection{Computational cost}

MTIDR adds little to the cost of IDR. In each iteration, it requires one extra forward pass of the teacher for the consistency term and one EMA update of the teacher weights. The extra memory is a second copy of the network weights, which is small for the lightweight U-Net used here. All experiments are conducted on an NVIDIA RTX 2080 Ti GPU with 11 GB of memory. Table~\ref{tab3} summarizes the memory usage and training time for the five test datasets. The memory usage of MTIDR is only a few megabytes higher than that of IDR, and its training time is only slightly longer. Inference is identical for both methods, as they both apply a single network to the observed data. Therefore, the training efficiency of MTIDR is highly comparable to that of IDR. If the consistency loss is removed, as the previous subsection suggests is possible, the extra forward pass disappears and the training cost becomes essentially the same as that of IDR.

\begin{table}[htbp]
    \centering
    \caption{Computational cost comparison between IDR and MTIDR.}
    \label{tab3}
    \resizebox{\textwidth}{!}{
        \begin{tabular}{lcccccccc}
            \toprule
            \multirow{2}{*}{} & \multicolumn{2}{c}{Random noise} & \multicolumn{2}{c}{Random and coupling noise} & \multicolumn{2}{c}{DAS VSP} & \multicolumn{2}{c}{FORGE data} \\
            \cmidrule(lr){2-3} \cmidrule(lr){4-5} \cmidrule(lr){6-7} \cmidrule(lr){8-9}
            & IDR & MTIDR & IDR & MTIDR & IDR & MTIDR & IDR & MTIDR \\
            \midrule
            Memory usage (MiB) & 3749 & 3751 & 3081 & 3083 & 3083 & 3087 & 3081 & 3083 \\
            Cost time (min) & 46 & 50 & 45 & 50 & 17 & 19 & 22 & 24 \\
            \bottomrule
        \end{tabular}
    }
\end{table}

\subsection{Limitations and extensions}

MTIDR inherits the main requirement of IDR: the noise samples $\mathbf{n}_{\mathrm{e}}$ must represent the noise in the data. In our examples, they are taken from the recording before the first arrivals or extracted by EMD. Noise that is not present in these samples, such as harmonic noise from nearby machinery or fading noise in the interrogator, cannot be learned and will remain in the result. A second point concerns the decay coefficient. Its effective averaging window is measured in iterations, so the number of iterations per epoch affects the behavior of a given $\beta_{\max}$. For datasets much smaller or larger than ours, $\beta_{\max}$ may need to be adjusted accordingly.

On the other hand, the EMA teacher depends neither on the network architecture nor on the Noisier2Noise construction of the training pairs. It can be applied to any self-supervised method that refines its own pseudo-labels, for example, other processing tasks such as ground-roll attenuation that face the same risk of error accumulation. Extending MTIDR to 3D DAS data and to such tasks is a direction for future work.

\section{CONCLUSIONS}

We proposed MTIDR, a self-supervised denoising method for distributed acoustic sensing (DAS) data that integrates the Mean Teacher framework into the Noisier2Noise-based iterative data refinement (IDR) framework. In IDR, the teacher that produces the pseudo-labels is a hard copy of the student from the previous epoch. As a result, the training target changes abruptly between epochs, and errors in the copied weights can accumulate over the refinement process. MTIDR keeps the two-stage structure of IDR but replaces this hard copy with an exponential moving average (EMA) teacher that is updated at every iteration. An adaptive decay schedule lets the teacher follow the student closely during warm-up and become more stable during refinement, and a consistency loss with a gradually increasing weight provides additional supervision from the teacher. The proposed method requires no clean labels and adds no trainable parameters. Synthetic tests demonstrated that MTIDR suppresses coupling noise more completely than IDR and causes less damage to the effective signal. Its performance also remained stable during training, whereas that of IDR fluctuated and degraded in the late stage. Applications to a DAS vertical seismic profile record and two Utah FORGE records confirmed these advantages, with less signal leakage and more complete removal of strong coherent noise. Because the EMA teacher does not depend on the network or on how the training pairs are built, it can also benefit other self-supervised methods that refine their own pseudo-labels.

\section{Acknowledgment}
This work is supported by the National Natural Science Foundation of China (No.~42404140), the National Science and Technology Major Project for Novel Oil and Gas Exploration and Development---``Full-wavefield Seismic Exploration Technology and Equipment''---Sub-project 4: ``Full-wavefield Joint Full-band Depth-domain Refined Modeling and Imaging Technology'' (Sub-project No.~2026ZD1400904), and the Self-determined Project of the State Key Laboratory of Precision Geodesy (No.~YB202606). The author Shijun Cheng gratefully acknowledges the support of King Abdullah University of Science and Technology for this research. The authors are grateful to Yangkang Chen for making the colormap software package ``cseis'' openly available, and to the PyTorch deep learning library for enabling the implementation of the proposed method. The authors also thank the Utah FORGE project, funded by the U.S. Department of Energy, for making the FORGE dataset openly available through the Geothermal Data Repository.

\section{Code and Data Availability}

\subsection{Code availability}

The source code of IDR and MTIDR used in this study, including the training and prediction scripts and the configuration files for all numerical and field-data examples, is publicly available at \url{https://github.com/RCCEG-APM/MTIDR-DAS}. The code is implemented in PyTorch and released under the MIT license.

\subsection{Dataset availability}

The training and test data used in this study are archived on Zenodo at \url{https://doi.org/10.5281/zenodo.25052925} under the Creative Commons Attribution 4.0 International (CC BY 4.0) license. The archive contains (1) the training patches and the test data of the two synthetic examples (random noise, and random plus coupling noise), together with the noise-free synthetic data; and (2) the training patches, the noise samples, and the test records of the two Utah FORGE field-data examples. The synthetic data are generated from the SEAM Phase I model \citep{fehler2011seam}. The original Utah FORGE DAS data are publicly available from the Geothermal Data Repository (GDR) of the U.S. Department of Energy \citep{GDR_Dataset_697}. The noise records used to build the synthetic noisy data and the DAS VSP field data are confidential and are not publicly available.

\subsection{Pre-trained model}

The pre-trained IDR and MTIDR models for the two synthetic examples and the two Utah FORGE examples are also archived on Zenodo at \url{https://doi.org/10.5281/zenodo.25052925}. The models for the FORGE data with weak signals are obtained by fine-tuning the models trained on the FORGE data with strong signals. The pre-trained models for the DAS VSP data are not released because the data are confidential.

\bibliographystyle{unsrtnat}
\bibliography{references}

\end{document}